\documentclass[11pt,letterpaper]{preprint}
\ifdefined\XeTeXversion
  \microtypesetup{tracking=false}
\fi
\usepackage[comma,numbers,sort,compress]{natbib}
\usepackage{algorithm,algorithmic}
\usepackage{amsmath,amssymb,booktabs,tabularx,multirow}
\usepackage{graphicx}
\usepackage{tikz}
\usetikzlibrary{arrows.meta}
\graphicspath{{assets/}}
\newcolumntype{Y}{>{\raggedright\arraybackslash}X}
\title{MEMI: Reverse-Engineering What Robots Should Remember}
\shorttitle{MEMI: Reverse-Engineering What Robots Should Remember}
\usepackage{fontawesome}
\renewcommand{\titlefont}{\normalfont\bfseries\fontsize{17}{19.1}\selectfont}
\renewcommand{\absfont}{\linespread{1}\fontsize{10.8}{13.3}\selectfont}
\renewcommand{\Authfont}{\normalfont\bfseries\fontsize{9}{13}\selectfont}
\makeatletter
\renewcommand{\author}[1]{\gdef\@author{\Authfont #1}}
\author{Sooyoung Ryu$^{\ast}$, \, Yinpei Dai$^{\dagger}$, \, Yilun Du$^{\ddagger}$, \,
  Chelsea Finn$^{\text{\S}}$, \, Yuejiang Liu$^{\text{\S}}$\\[0.4em]
  {\Affilfont $^{\ast}$Seoul National University \,\, $^{\dagger}$University of Michigan
   \,\, $^{\ddagger}$Harvard University \,\, $^{\text{\S}}$Stanford University}}
\renewcommand{\maketitle}{%
  \thispagestyle{firststyle}%
  \begingroup
    \setlength{\parskip}{0pt}\raggedright
    {\titlefont\@title\par}%
    \vskip 10pt
    {\@author\par}%
    \vskip 9pt
    \hrule height 1pt
  \endgroup}
\makeatother
\definecolor{footerlink}{HTML}{00134D}
\fancypagestyle{firststyle}{%
  \fancyhf{}%
  \fancyfoot[L]{\fontsize{10.8}{12.8}\selectfont
    \hypersetup{urlcolor=footerlink}%
    \href{https://memi-robot.github.io}{\raisebox{-0.25em}{\includegraphics[height=1em]{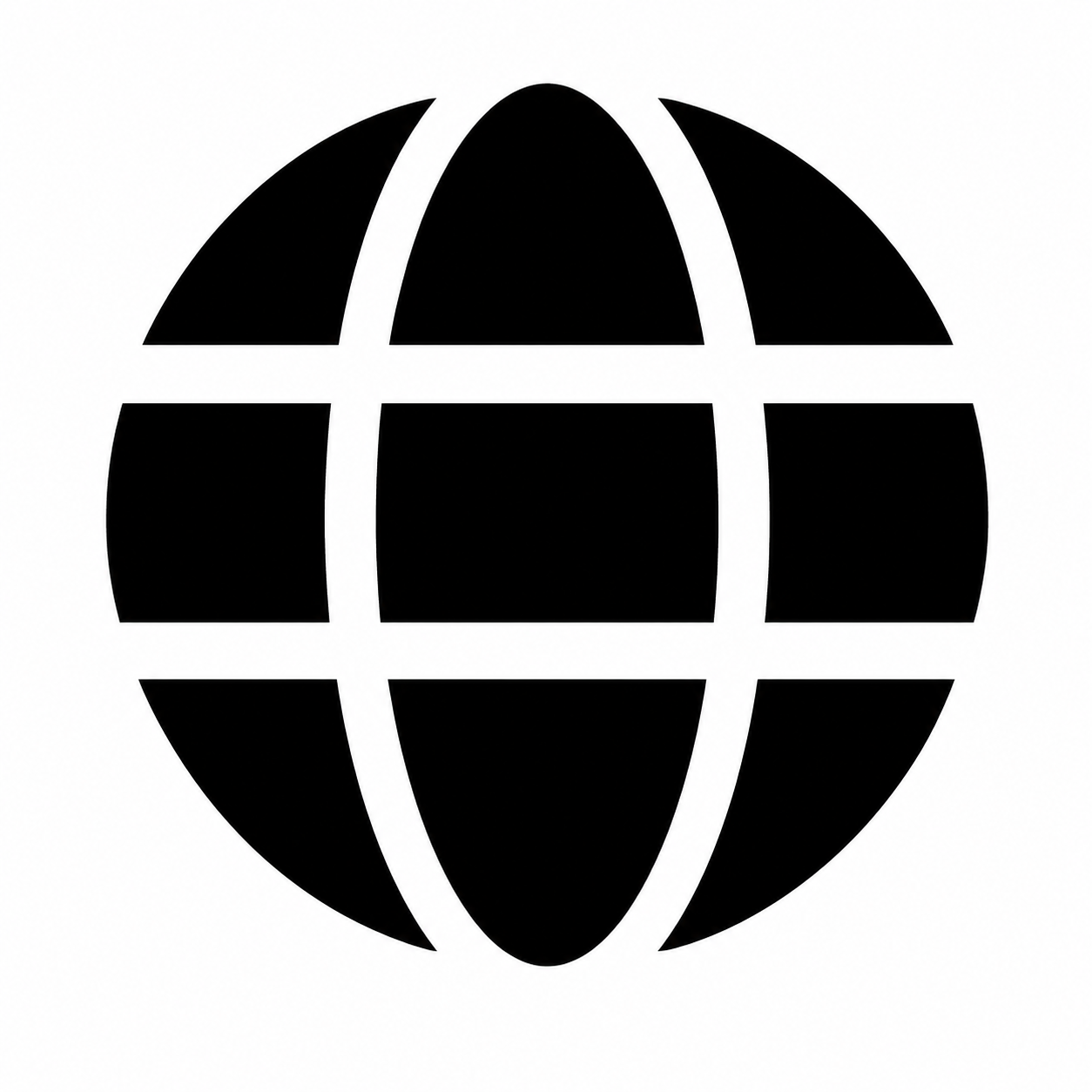}}~\texttt{\bfseries memi-robot.github.io}}\quad
    \href{https://github.com/memi-robot/memi}{\faGithub~\texttt{\bfseries memi-robot/memi}}}}
\usepackage{etoolbox}
\usepackage{placeins}
\AtBeginEnvironment{table*}{\let\small\scriptsize}
\begin{document}
\maketitle
\enlargethispage{10pt}
\medskip
\begin{minipage}{\textwidth}
  \captionsetup{type=figure,font=small}
  \centering
  \includegraphics[width=.905\linewidth]{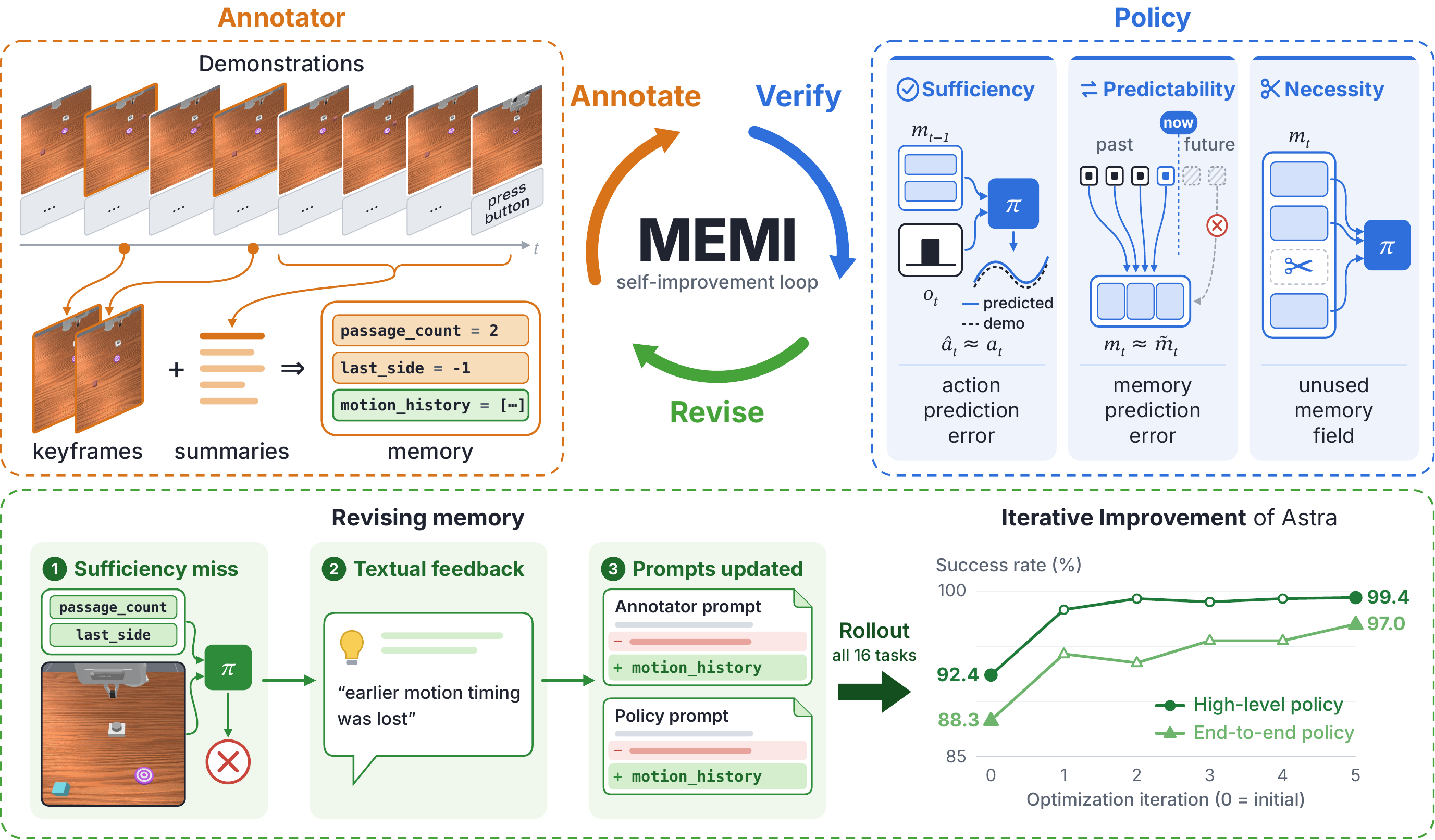}
  \caption{\textbf{Overview of MEMI.} Expert demonstrations show how a robot should act, but do not directly reveal what it should remember. MEMI addresses this problem using multimodal reasoning models in two roles. The annotator infers what to remember at each step, and the policy uses this memory to predict actions. The policy's mistakes reveal gaps in the memory annotations and guide revisions to both the annotator and policy prompts. Jointly refining memory supervision and policy behavior improves task performance in simulation and on a physical robot.}
  \label{fig:overview}
\end{minipage}\par

\medskip
{\absfont\noindent\textbf{Abstract:} Long-horizon robotic tasks often require memory, yet identifying what information should be remembered remains a fundamental challenge. Existing approaches typically rely on human-written or model-generated annotations, such as textual summaries or visual keyframes. Unlike demonstrated actions, however, the memories underlying them are not directly observable, making such prescribed annotations potentially suboptimal as training targets. To address this, we introduce MEMI, a framework that casts robot memory modeling as an inverse problem: reasoning backward from demonstrated actions to infer the memories that support them. We constrain this underdetermined problem with three principles: (i) sufficiency, preserving the information needed to reproduce demonstrated actions; (ii) predictability, ensuring that memory can be reliably reconstructed from experience; and (iii) necessity, excluding information irrelevant to downstream actions. We instantiate MEMI using reasoning models in two complementary roles, each guided by its own prompt. An annotator model infers memory targets from complete demonstrations, and a policy model updates memory and predicts actions from its previous memory and current observation. By iteratively refining both prompts from the prediction errors, MEMI enables robot memory to self-improve beyond its initial supervision. Across 16 RoboMME, 5 MIKASA, and 2 real-world tasks, MEMI substantially boosts the performance of reasoning models on history-critical robotic manipulation. MEMI with GPT-6 Astra achieves 97.0\% end-to-end success on RoboMME without a low-level controller and 99.4\% when paired with one, nearly solving the benchmark for the first time.
\par}
\clearpage
\section{Introduction}
\label{sec:intro}

Long-horizon manipulation often requires robots to retain information from past experience, such as which subtasks they have completed or where an object was last seen before becoming occluded~\cite{dai2026robomme,chen2026rmbench,lei2026robomemarena}. Recent approaches equip robot policies with memory by providing access to past observations~\cite{yin2026simplememvla,choi2026ponderpounce,jedlicki2026embodiedastra}, learning to encode, retrieve, or select information from past observations~\cite{shi2026memoryvla,fang2025sam2act,liu2026t2mem,rath2026keyframe}, or maintaining explicit records of task-relevant states and events~\cite{yoneda2024statler,liu2026ecomem}. Explicit memory, in particular, enables direct supervision of what a policy should remember. Such supervision can take the form of textual summaries of past events~\cite{torne2026mem,lin2025onetwovla} or selected visual keyframes~\cite{sridhar2026memer}. These annotations remain fixed throughout policy training. However, unlike the actions in a demonstration, the memory that supports each action is not directly observable, so any prescribed annotation is a hypothesis about what the policy needs to remember. This raises a central question: \emph{How can a robot learn to improve its memory beyond its initial annotations?}

To address this question, we introduce MEMI, a framework that jointly refines memory supervision and the policy that uses it. Our key insight is that a policy's prediction errors can reveal what is missing from its memory annotations. We thus cast robot memory modeling as an inverse problem, reasoning backward from demonstrated actions to infer the memories that support them. This problem is inherently underdetermined, as multiple memories can explain the same actions. A useful memory must not only support these actions, but also be reconstructible from information available during execution and avoid retaining irrelevant details. We therefore formulate three complementary principles of effective memory: \emph{sufficiency}, preserving information needed for demonstrated actions; \emph{predictability}, ensuring that memory can be reconstructed from the current observation and previous memory; and \emph{necessity}, excluding information irrelevant to downstream actions.

MEMI represents memory as a set of field--value pairs that can store textual information, such as the number of times a moving cube has crossed a target, or references to visual keyframes, such as images of the cube crossing the target. MEMI uses multimodal reasoning models in two roles. An annotator examines complete demonstrations in hindsight to infer what should be remembered, while a policy predicts actions and memory updates from the current observation and annotated previous memory. Inspired by TextGrad~\cite{yuksekgonul2025textgrad}, we use discrepancies in action predictions, memory updates, and reported memory usage as textual feedback to revise both prompts. This closes the loop between memory supervision and policy learning: policy errors guide what the annotator asks the robot to remember, while the policy adapts to the revised memory. The entire process operates offline on recorded demonstrations, without updating model weights or requiring human-provided memory annotations.

In summary, our contributions are twofold: (i) we formulate memory supervision as an inverse problem, and (ii) we introduce an offline self-improvement framework that jointly refines memory supervision and policy behavior. We hypothesize that revising memory targets in response to policy errors is more effective than refining the policy alone with fixed targets. We evaluate MEMI on 16 RoboMME tasks, 5 MIKASA-Robo tasks, and 2 real-robot tasks, observing consistent improvements over fixed memory supervision. Notably, after just five refinement iterations, the cost-efficient Claude Haiku 5.5 achieves human-level success as a high-level planner on RoboMME. With the frontier model GPT-6 Astra, MEMI further achieves 97.0\% end-to-end success without a low-level controller, up from 89.9\% with policy-only refinement, and 99.4\% with a ground-truth low-level controller, nearly solving RoboMME for the first time. Beyond simulation, MEMI raises success on two real-robot tasks from 55\% to 85\%. Our results suggest that robot memory should not be prescribed in advance, but learned and refined alongside the policy that uses it.

\section{Related Work}
\label{sec:related}

\paragraph{Memory for Robotic Policies.}
Long-horizon manipulation often requires a robot to act on information absent from its current observation, a challenge isolated by recent memory benchmarks~\cite{dai2026robomme,chen2026rmbench,lei2026robomemarena}.
One approach gives policies direct access to past observations, from sampled frames to long histories processed in a multimodal model's native context~\cite{dai2026robomme,yin2026simplememvla,choi2026ponderpounce,jedlicki2026embodiedastra}.
Another learns to store and retrieve features in a memory bank~\cite{shi2026memoryvla,fang2025sam2act}.
A parallel line of work makes the contents of memory explicit through labeled summaries, visual keyframes, or structured records drawn from a predefined concept library~\cite{torne2026mem,lin2025onetwovla,sridhar2026memer,liu2026ecomem}.
Others track objects and their relations in an explicit world state~\cite{yoneda2024statler} or supervise attention with annotated links between past events and later decisions~\cite{yue2024memory}.
Demonstrated actions can also guide what to retain, either by shaping a memory encoded in fast weights or by identifying informative keyframes~\cite{liu2026t2mem,rath2026keyframe}.
Our work uses complete demonstrations to infer explicit memory annotations in hindsight.
We refine both the fields and what they record jointly with the policy that must reconstruct and use them during execution.

\paragraph{Inverse Modeling from Demonstrations.}
Inverse modeling seeks to infer the latent variables underlying observed behavior.
Prior work has inferred rewards that explain expert choices~\cite{ng2000irl,ziebart2008maximum,finn2016gcl}, constraints that rule out lower-cost alternatives~\cite{chou2020constraints}, and latent skills underlying successive segments~\cite{kipf2019compile}.
When demonstrations lack action labels, inverse dynamics models can infer actions from state transitions~\cite{torabi2018bco} or video sequences~\cite{baker2022vpt} to provide supervision for policy learning.
Our work shares the idea of inferring missing supervision from demonstrations.
In our setting, the actions are given, and we infer the memory needed to reproduce them.

\paragraph{Prompt Optimization.}
Prompt optimization adapts language model programs by refining their instructions or in-context examples.
One line of work uses downstream task scores to guide the search over candidate prompts~\cite{zhou2023ape,yang2024opro,opsahlong2024mipro}.
Other methods turn prediction errors and execution traces into textual critiques that explain failures and suggest revisions~\cite{pryzant-etal-2023-automatic,wang2024promptagent,agrawal2026gepa}.
When several components interact, the structure of the computation helps trace failures to the components whose prompts should be revised~\cite{yuksekgonul2025textgrad,cheng2024trace,yin2025llmautodiff}.
MEMI applies this approach to memory learning.
Textual critiques of policy failures guide revisions to the policy prompt and the annotator prompt that governs how its memory targets are generated.

\paragraph{Self-Improving Agentic Systems.}
Language agents can use feedback to refine a response within an attempt or retain lessons for later attempts and tasks~\cite{madaan2023self,shinn2023reflexion,zhang2026agentic}.
Evaluator-guided search extends iterative refinement to algorithms and agent implementations~\cite{novikov2025alphaevolve,zhang2026darwin}.
In robotics, human corrections have been used to acquire reusable knowledge and train high-level policies~\cite{zha2024droc,shi2024yell}.
Automated evaluation of robot behavior has also guided revisions to reward functions, control programs, and policy training procedures~\cite{ma2023eureka,lu2026aspire,xiao2026enpire}.
We close the loop offline by using policy errors on recorded demonstrations to guide the annotator in revising memory targets for the next round of policy refinement.

\section{Method}
\label{sec:method}

\subsection{Memory modeling as an inverse problem}
\label{sec:inverse}

We consider imitation learning from a dataset of robot demonstrations \(\mathcal E\). Each episode contains a task instruction \(q\) and observation--action pairs \(\{(o_t,a_t)\}_{t=1}^{T}\). Each time step \(t\) corresponds to a policy decision. Depending on the setting, actions are either language subgoals executed by a fixed low-level policy \cite{shi2025hirobot,geminirobotics2025gemini15} or end-effector waypoint poses executed directly. In long-horizon tasks, the current observation is often not enough to choose the next action, which also depends on what happened earlier.

A common design summarizes the observation history in an explicit memory state \(m_t\). Here, we represent memory as field--value pairs, analogous to the slot--value pairs of dialogue state tracking~\cite{williams2016dstc,budzianowski2018multiwoz}. For example, when a robot needs to count how many times a moving cube has crossed a target, the textual field \texttt{passage\_count = 2} records that two crossings have occurred. When the robot needs to estimate the cube's motion, the visual field \texttt{keyframes = [0, 16, 32]} identifies past observations at those time steps. This representation accommodates both textual and visual information within a common structure.

\begin{figure*}[t]
  \centering
  \includegraphics[width=\linewidth]{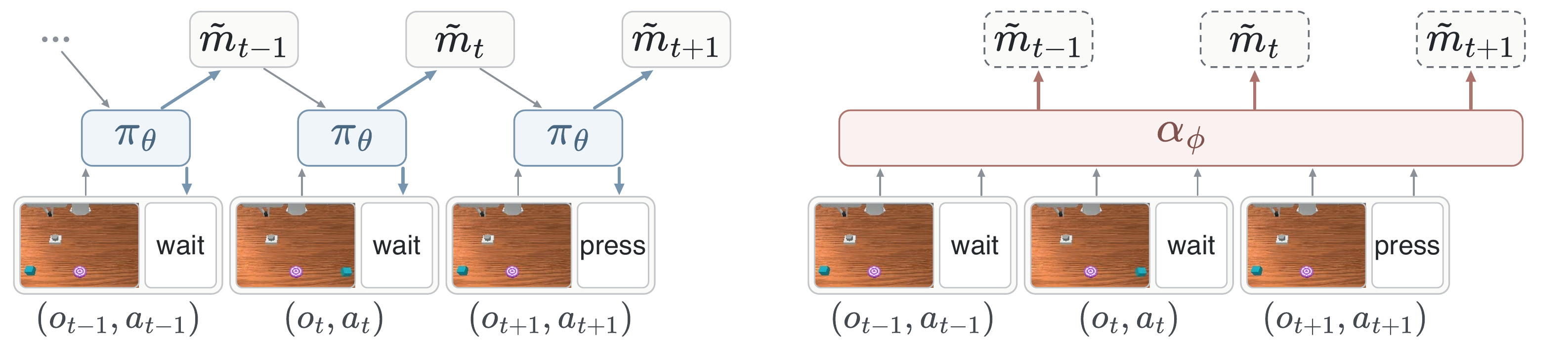}\par
  \vspace{3pt}
  {\small\noindent\makebox[.43\linewidth]{(a) Forward Problem}\hfill
    \makebox[.51\linewidth]{(b) Backward Problem}\par}
  \caption{\textbf{Forward policy learning and inverse memory modeling.}
    (a) Given memory annotations \(\tilde m\), the policy \(\pi_\theta\) updates memory and predicts actions one step at a time.
    (b) Given the observations and actions from a complete demonstration, the annotator \(\alpha_\phi\) infers in hindsight what the robot needed to remember at each step to explain the demonstrated actions.}
  \label{fig:forward-inverse}
\end{figure*}

Given memory annotations \(\tilde m_{1:T}\), our goal is to learn a policy that updates the memory and predicts the next action:
\begin{equation}
  \left(m_t,\hat a_t\right) = \pi_\theta\!\left(q,o_t,\tilde m_{t-1}\right).
  \label{eq:policy}
\end{equation}
The policy \(\pi_\theta\) is instantiated as a multimodal reasoning model guided by a policy prompt \(\theta\). Its two outputs, the memory \(m_t\) and the action \(\hat a_t\), are supervised by the annotated memory \(\tilde m_t\) and the demonstrated action \(a_t\). During training, the policy conditions on the annotated memory \(\tilde m_{t-1}\) via teacher forcing, starting from the memory \(\tilde m_0=m_0\) at the initial time step. At deployment, the policy conditions on its own memory \(m_{t-1}\) instead.

As shown in Fig.~\ref{fig:forward-inverse}(a), fixing the memory annotations yields a forward problem: learning to maintain and use a prescribed memory to reproduce demonstrated actions, as in much of the prior work~\cite{torne2026mem,lin2025onetwovla,sridhar2026memer}. Unlike actions, however, the memory behind each action is never observed, so a prescribed annotation may miss what the policy needs to remember.

We thus explicitly treat the memory annotation as a latent variable, inferred by an annotator \(\alpha_\phi\) from complete demonstrations:
\begin{equation}
  \tilde m_{1:T} = \alpha_\phi\!\left(q,o_{1:T},a_{1:T}; \pi_\theta\right).
  \label{eq:annotator}
\end{equation}
The annotator is also instantiated as a multimodal reasoning model, guided by an annotator prompt \(\phi\). This prompt specifies what to remember: which fields the memory contains and what each one records. Unlike the policy, the annotator sees each episode in hindsight, including future observations and actions. Figure~\ref{fig:forward-inverse}(b) illustrates the inverse problem of optimizing \(\phi\): inferring what to remember from the actions that memory must explain. This formulation draws inspiration from inverse optimal control \cite{finn2016gcl} and inverse reinforcement learning \cite{ng2000irl}, which infer a cost or reward that explains demonstrated behavior. We optimize the policy prompt \(\theta\) jointly with \(\phi\), so that the policy keeps pace as its memory supervision changes. This recalls expectation--maximization~\cite{dempster1977em}, in that the annotator infers latent memory and the policy learns from those targets.

\subsection{Three principles of effective memory}
\label{sec:principles}

The inverse problem in Eq.~\ref{eq:annotator} is inherently underdetermined: many memory annotations can explain the same actions, but not all provide useful memory. Some omit information needed for actions, include information the policy cannot obtain online, or retain fields that are never used. Inspired by the information bottleneck principle~\cite{tishby1999ib}, which trades relevance against compression, we address these issues through three principles of effective memory, each measured with a criterion for evaluating how well it is satisfied.

\begin{itemize}[itemsep=0.5\baselineskip]
  \item \textbf{Sufficiency.} Memory should preserve the information needed to reproduce demonstrated actions. We measure sufficiency by the action discrepancy
  \begin{equation}
    \mathcal L_{\mathrm{suf}}(\phi,\theta) = \frac{1}{N} \sum_{t\in\mathcal E} \mathcal D_a\!\left(\hat a_t,a_t\right),
    \label{eq:suf}
  \end{equation}
  where \(t\in\mathcal E\) ranges over all time steps of the demonstrations, \(N\) is their total number, and \(\mathcal D_a\) measures the discrepancy between predicted and demonstrated actions. An error points either to information missing from the memory or to a policy prompt that fails to use it.
  \item \textbf{Predictability.} Memory should be reliably reconstructible from experience. Because the annotator sees the future, it could write hindsight into memory, for instance by copying the next demonstrated action. Under teacher forcing, such a memory would make sufficiency trivial, yet the policy could never produce it at deployment. We therefore require the policy to reconstruct each annotation from the current observation and the previous \emph{annotated} memory:
  \begin{equation}
    \mathcal L_{\mathrm{pred}}(\phi,\theta) = \frac{1}{N} \sum_{t\in\mathcal E} \mathcal D_m\!\left(m_t,\tilde m_t\right),
    \label{eq:pred}
  \end{equation}
  where \(\mathcal D_m\) measures the discrepancy between memory states. A mismatch points either to an annotation that cannot be reconstructed online or to a policy prompt that does not explain how to update it.
  \item \textbf{Necessity.} Memory should exclude information irrelevant to downstream actions. Extra fields add context that the policy must maintain and sift through without improving its actions. Let \(\mathcal F_\phi\) be the set of fields specified by the annotator prompt. Along with its memory and action, the policy reports the fields \(U_t\subseteq\mathcal F_\phi\) that it uses for its action at step \(t\). We penalize fields that are never reported as used:
  \begin{equation}
    \mathcal L_{\mathrm{nec}}(\phi,\theta) = \left| \mathcal F_\phi \setminus \bigcup_{t\in\mathcal E}U_t \right|.
    \label{eq:nec}
  \end{equation}
\end{itemize}

Together, the three criteria define a joint objective over the annotator and policy prompts:
\begin{equation}
  \min_{\phi,\theta}\; \mathcal L_{\mathrm{suf}}(\phi,\theta) + \mathcal L_{\mathrm{pred}}(\phi,\theta) + \mathcal L_{\mathrm{nec}}(\phi,\theta).
  \label{eq:objective}
\end{equation}
The objective couples what the annotator asks the policy to remember with how the policy maintains and uses that memory.

\subsection{Joint optimization via textual feedback}
\label{sec:loop}

Solving Eq.~\ref{eq:objective} amounts to searching over two text prompts. Its terms, however, are not differentiable with respect to these prompts, so gradient-based optimization does not directly apply. We thus optimize Eq.~\ref{eq:objective} with a textual analogue of stochastic gradient descent \cite{yuksekgonul2025textgrad}, in which critiques of prediction errors take the place of gradients. Each iteration consists of three stages, summarized in Algorithm~\ref{alg:memi}. A forward pass annotates and evaluates a minibatch of episodes. A backward pass turns failures into textual critiques. A revision stage then updates both prompts. Besides the annotator and the policy, whose prompts are learned, MEMI uses reasoning models with fixed prompts for the remaining roles. An initializer first examines a few training demonstrations and writes the initial prompts \(\phi^{(0)}\) and \(\theta^{(0)}\). Table~\ref{tab:roles} in Appendix~\ref{app:prompt-optimization} lists the inputs and outputs of each model call in Algorithm~\ref{alg:memi}.

\begin{algorithm}[t]
  \caption{\textbf{MEMI: Reverse-Engineering What Robots Should Remember}}
  \label{alg:memi}
  \definecolor{memikey}{HTML}{684395}
  \definecolor{memifunc}{HTML}{235A9B}
  \definecolor{meminote}{HTML}{257065}
  \newcommand{\kw}[1]{\textcolor{memikey}{\textbf{#1}}}
  \newcommand{\fn}[1]{\textcolor{memifunc}{#1}}
  \begingroup
  \fontencoding{T1}\fontfamily{lmtt}\fontsize{9.5}{11.8}\selectfont
  \setlength{\parskip}{0pt}
  \newcommand{\codeline}[3]{\noindent
    \makebox[3em][r]{\textcolor{black!55}{\footnotesize #1}\hspace{1em}}%
    \hspace*{#2\dimexpr4\fontdimen2\font\relax}#3\par}
  \newcommand{\noted}[2]{#1\hfill\makebox[23\fontdimen2\font][l]{\textcolor{meminote}{\# #2}}}
  \vspace{2pt}
  \codeline{1}{0}{\noted{\kw{def} \fn{memi}(E):}{E: episodes}}
  \codeline{2}{1}{\noted{annotator, policy = \fn{initialize}(E)}{initial prompts}}
  \codeline{3}{1}{optimizer = \fn{TextualSGD}([annotator.prompt, policy.prompt])}
  \codeline{4}{1}{\noted{\kw{for} batch \kw{in} \fn{minibatches}(E):}{fresh minibatch}}
  \codeline{5}{2}{\noted{memory\_labels = \fn{annotator}(batch)}{in hindsight}}
  \codeline{6}{2}{\noted{loss = \fn{evaluate}(policy, batch, memory\_labels)}{Eqs.\ (\ref{eq:suf})--(\ref{eq:objective})}}
  \codeline{7}{2}{\noted{loss.\fn{backward}()}{critique errors}}
  \codeline{8}{2}{\noted{optimizer.\fn{step}()}{revise prompts}}
  \codeline{9}{1}{\kw{return} annotator, policy}
  \vspace{8pt}
  \codeline{10}{0}{\kw{def} \fn{evaluate}(policy, batch, memory\_labels):}
  \codeline{11}{1}{loss, used = 0, \fn{set}()}
  \codeline{12}{1}{\kw{for} q, o\_curr, a\_curr, \~{m}\_prev, \~{m}\_curr \kw{in} \fn{steps}(batch, memory\_labels):}
  \codeline{13}{2}{m\_curr, \^{a}\_curr, U\_curr = \fn{policy}(q, o\_curr, \~{m}\_prev)}
  \codeline{14}{2}{\noted{loss += \fn{dist}(\^{a}\_curr, a\_curr)}{sufficiency}}
  \codeline{15}{2}{\noted{loss += \fn{dist}(m\_curr, \~{m}\_curr)}{predictability}}
  \codeline{16}{2}{used \textbar{}= U\_curr}
  \codeline{17}{1}{\noted{loss += \fn{len}(\fn{fields}(memory\_labels) - used)}{necessity}}
  \codeline{18}{1}{\kw{return} loss}
  \endgroup
\end{algorithm}

\textbf{Forward.} At iteration \(k\), we independently sample a minibatch of training episodes \(\mathcal B^{(k)}\). The annotator \(\alpha_{\phi^{(k)}}\) annotates memory on each episode. The policy \(\pi_{\theta^{(k)}}\) then predicts memory updates and actions at every step under teacher forcing, reporting which fields it uses. Each criterion in Eqs.~\ref{eq:suf}--\ref{eq:nec} yields its own failures: steps with action errors, steps with memory mismatches, and fields that are never used. In practice, we also flag fields that the policy reports using in at most 5\% of minibatch steps (Appendix~\ref{app:feedback}).

\textbf{Backward.} Each action error or memory mismatch is first diagnosed on its own, attributing the fault to the memory annotation, the policy prompt, or both, together with the fact or instruction that would have prevented it. These diagnoses and the flagged fields are then merged across episodes into prompt-level critiques \(d\phi\) and \(d\theta\).

\textbf{Revise.} An optimizer updates both prompts from \(d\phi\) and \(d\theta\), conditioning on the history of earlier prompts and their feedback, to produce \(\phi^{(k+1)}\) and \(\theta^{(k+1)}\). The new annotator prompt changes the memory annotations of the next iteration. The new policy prompt changes how the policy maintains and uses them.

The entire loop runs offline on recorded demonstrations, without environment interaction. After \(K\) iterations, MEMI returns \(\phi^{(K)}\) and \(\theta^{(K)}\). The annotator is needed only during training. At deployment, the policy \(\pi_{\theta^{(K)}}\) starts from \(m_0\) and conditions on its own memory, using \(m_{t-1}\) in place of \(\tilde m_{t-1}\) in Eq.~\ref{eq:policy}, and updates it as new observations arrive. Because the memory annotations are themselves learned, robot memory can self-improve beyond its initial supervision.

\section{Experiments}
\label{sec:experiments}

We investigate whether jointly refining memory supervision and policy behavior improves performance on memory-dependent manipulation tasks. Specifically, we address the following research questions:
\begin{enumerate}[label=\textbf{RQ\arabic*.},leftmargin=*,itemsep=2pt]
  \item Does MEMI improve task performance across different policies and manipulation tasks?
  \item Does refining memory supervision improve performance beyond optimizing the policy alone?
  \item How does each of the three proposed principles contribute to memory refinement?
  \item How does MEMI change what a robot remembers and how it updates its memory?
  \item Do the gains of MEMI carry over to physical robot manipulation?
\end{enumerate}

\subsection{Simulation Experiments}
\label{sec:planner}
\label{sec:e2e}

\paragraph{Experimental setup.}
We investigate whether MEMI improves task performance across different models, action spaces, and benchmarks (\textbf{RQ1}). We evaluate MEMI on two benchmarks of memory-dependent tabletop manipulation, RoboMME~\cite{dai2026robomme} and MIKASA-Robo~\cite{cherepanov2026mikasa}. On RoboMME, we evaluate 16 tasks with 50 test episodes per task. On MIKASA-Robo, we evaluate five tasks with 100 test episodes per task, following the official VLA evaluation protocol. We initialize the prompts with five expert demonstrations per task and refine them offline for five iterations, each using five independently sampled training episodes. For each benchmark, we report the mean success rate across tasks, weighting each task equally.

We evaluate four multimodal reasoning models from two families, GPT-6 (Astra and Luna) and Claude (Fable 5.1 and Haiku 5.5). For prompt initialization, memory annotation, and prompt optimization, we use Astra for both GPT-6 policies and Fable for both Claude policies.

We consider two action spaces. In high-level planning (\textbf{Plan}), the policy predicts language subgoals. In end-to-end control (\textbf{Act}), it predicts end-effector waypoints. We evaluate all four models in the Plan setting on RoboMME and Astra in the Act setting on both benchmarks. Further experimental details are provided in Appendix~\ref{app:sim-details}.

\paragraph{Baselines.}
We compare MEMI against two baselines, FullHist and Init.
\begin{itemize}
  \item \textbf{FullHist} conditions the policy on the entire observation history in a zero-shot setting without explicit memory or prompt optimization, following prior work~\cite{jedlicki2026embodiedastra}.
  \item \textbf{Init} keeps the annotator and policy prompts fixed after initialization.
  \item \textbf{MEMI (ours)} starts from the same prompts as Init and jointly refines them using feedback from the three principles of effective memory.
\end{itemize}

\begin{figure}[t]
  \centering
  \includegraphics[width=\linewidth]{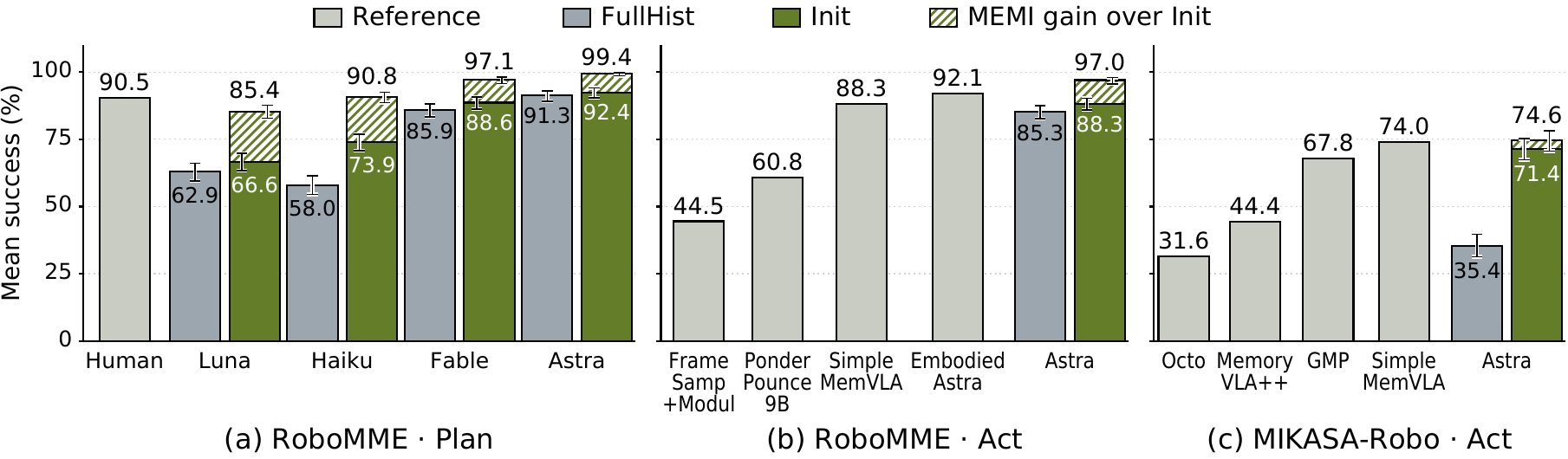}
  \caption{\textbf{Simulation results.} We show that MEMI consistently outperforms Init across models, action spaces, and benchmarks. While Init keeps the initial annotator and policy prompts fixed, MEMI jointly refines both prompts. Error bars denote 95\% Wilson confidence intervals.}
  \label{fig:sim-results}
\end{figure}

\paragraph{High-level planning.}
Following RoboMME’s grounded subgoal protocol, the policy selects a language subgoal from a predefined set at each step and specifies the target object’s pixel coordinates when required. The policy receives a textual description of visible objects and their pixel coordinates in the front camera image, obtained from the simulator’s semantic segmentation. RoboMME’s ground-truth low-level controller then executes the subgoal using its internal motion planner.

As shown in Fig.~\ref{fig:sim-results}(a), Init outperforms FullHist across all four models, suggesting that explicit memory initialized from demonstrations can help policies use past observations. MEMI further improves upon Init across all four models, with the largest gains for Luna and Haiku. Haiku reaches a success rate comparable to that of human participants~\cite{dai2026robomme}. With GPT-6 Astra, MEMI achieves a mean success rate of 99.4\% across all 16 RoboMME tasks, nearly solving the benchmark in the high-level planning setting.

\paragraph{End-to-end control.}
Following Embodied-Astra~\cite{jedlicki2026embodiedastra}, the policy directly predicts end-effector waypoints and gripper commands. At each step, the policy receives the robot’s proprioceptive state and images from an external camera and a wrist camera. In addition to textual descriptions, the policy can store the indices of selected past frames in memory. As long as these indices remain in memory, the policy receives the corresponding images as visual keyframes alongside its current observations. We assess sufficiency by comparing predicted waypoints with those recorded in expert demonstrations. Table~\ref{tab:error-criteria} in Appendix~\ref{app:sim-details} summarizes the error criteria for both action spaces.

Figure~\ref{fig:sim-results}(b) shows that MEMI outperforms both FullHist and Init in end-to-end control on RoboMME. With GPT-6 Astra, MEMI achieves a mean success rate of 97.0\% across all 16 tasks without relying on RoboMME’s ground-truth low-level controller. Figure~\ref{fig:sim-results}(c) shows a similar pattern on MIKASA-Robo, where Init substantially outperforms FullHist and MEMI further improves upon Init. Figure~\ref{fig:detailed-results} in Appendix~\ref{app:per-task} shows how these gains vary across tasks for both Plan and Act. Together, these results indicate that joint refinement benefits both high-level planning and direct waypoint prediction.

\subsection{Contribution of Refining Memory Supervision}
\label{sec:ablation}

\begin{figure*}[t]
  \centering
  \includegraphics[width=\linewidth]{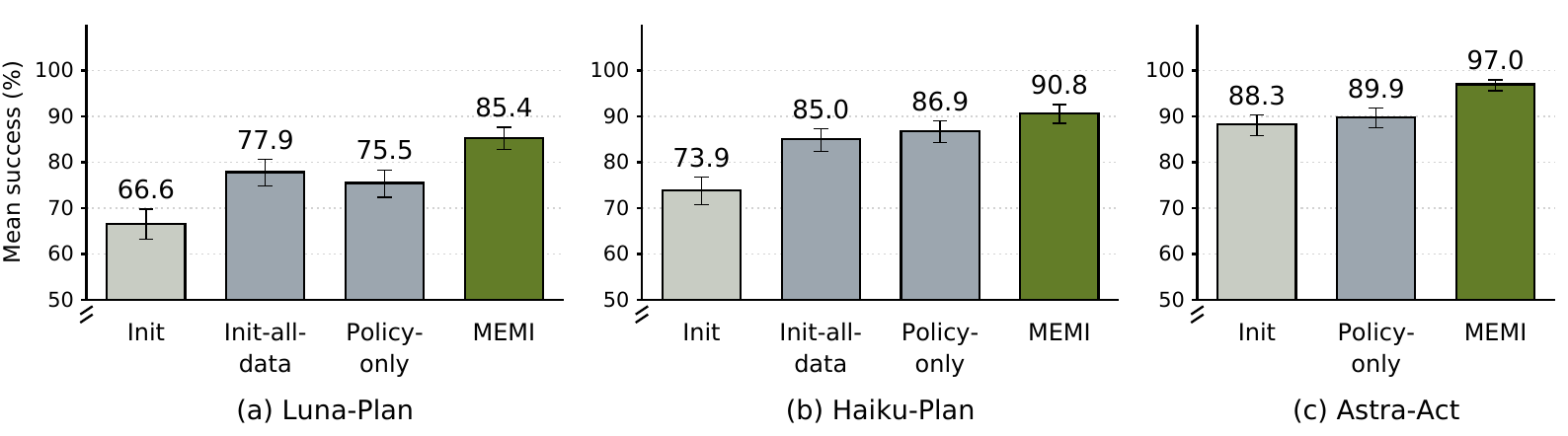}
  \caption{\textbf{Effect of refining memory supervision.} We show that jointly optimizing the annotator and policy prompts (MEMI) consistently outperforms optimizing the policy prompt alone (Policy-only). For both high-level planners, MEMI also outperforms initializing both prompts with all demonstrations encountered across MEMI iterations and keeping them fixed (Init-all-data). Error bars denote 95\% Wilson confidence intervals.}
  \label{fig:ablation}
\end{figure*}

While MEMI consistently outperforms Init, it remains unclear whether optimizing the policy alone would yield similar gains. We therefore isolate the contribution of refining memory supervision (\textbf{RQ2}).

\paragraph{Policy-only optimization.}
To isolate the contribution of refining memory supervision, we compare MEMI with a variant that keeps the annotator prompt fixed and optimizes only the policy prompt (Policy-only). Both conditions use the same initial prompts, all three memory principles, and five optimization iterations. Figure~\ref{fig:ablation} shows that while Policy-only consistently improves over Init, MEMI further improves performance across all three settings. For Astra-Act on RoboMME, joint optimization increases the mean success rate from 89.9\% to 97.0\% (Table~\ref{tab:task-ablations} in Appendix~\ref{app:ablations}). These results suggest that refining memory supervision provides additional gains beyond those achieved by optimizing the policy prompt alone.

\paragraph{Controlling demonstration exposure.}
To test whether access to more demonstrations alone explains MEMI's gains over Init, we compare MEMI with Init-all-data. This baseline follows the same procedure as Init but uses all unique demonstrations encountered during the corresponding MEMI run (23--28 per task) to initialize both prompts. The prompts then remain fixed. Figure~\ref{fig:ablation}(a,b) shows that Init-all-data outperforms Init on both Luna-Plan and Haiku-Plan, yet falls short of MEMI on both planners. These results suggest that iterative prompt refinement improves performance even when both methods have access to the same demonstrations.

\subsection{Roles of the Three Principles}
\label{sec:principle-effects}

\begin{figure}[H]
\begin{minipage}[c]{\dimexpr.5\linewidth-\columnsep\relax}
We examine how each principle of effective memory contributes to memory refinement (\textbf{RQ3}) by jointly optimizing both prompts while withholding feedback from one principle at a time.

\paragraph{Sufficiency.}
Figure~\ref{fig:principle-ablation} shows that withholding feedback on action prediction errors lowers the mean success rate of both planners. For Luna-Plan, success on StopCube falls from 94\% to 36\%.

\paragraph{Predictability.}
Withholding feedback on discrepancies between predicted and annotated memory also lowers mean success for both planners. For Luna-Plan, success on RouteStick drops from 84\% to 18\%. The benefits of sufficiency and predictability thus vary by task (Table~\ref{tab:task-ablations} in Appendix~\ref{app:ablations}).
\end{minipage}\hfill
\begin{minipage}[c]{.5\linewidth}
  \input{figures/principle_ablation}
\end{minipage}
\end{figure}

\paragraph{Necessity.}
For Haiku-Plan, necessity feedback reduces the total number of retained memory fields from 42 to 36 across the 16 tasks. Both planners achieve slightly higher mean success rates without this feedback, but neither difference is statistically significant in a paired McNemar test (Table~\ref{tab:paired-comparisons} in Appendix~\ref{app:statistics}). Thus, necessity feedback leads to more compact memory without a measurable gain in task success.

\subsection{Qualitative Results}
\label{sec:case-studies}

\newcommand{\csnohyph}{\hyphenpenalty=10000\relax}
\newcommand{\csfont}{\fontencoding{T1}\fontfamily{phv}\selectfont}
\newcommand{\csfield}[1]{{\fontencoding{T1}\fontfamily{pcr}\bfseries #1}}
\begin{figure*}[t]
  \centering
  \definecolor{cspast}{HTML}{5B6673}
  \definecolor{csbad}{HTML}{C0392B}
  \definecolor{csann}{HTML}{D9731A}
  \definecolor{csgood}{HTML}{4F7A1F}
  \begin{tikzpicture}[x=1pt,y=1pt,inner sep=0pt,outer sep=0pt,font=\csfont\fontsize{8.3}{10.5}\selectfont,
      t/.style={anchor=base west},c/.style={anchor=base},img/.style={anchor=south west},
      tag/.style={anchor=south east,text=white,inner sep=2.5pt},
      card/.style={rounded corners=2pt,line width=.5pt},
      detail/.style={anchor=north west,align=left,text width=135pt}]
    \newcommand{\cscomparison}[3]{%
      \fill[card,cspast!9] (0,0) rectangle (146,-54);
      \draw[card,draw=cspast!45,fill=white] (162,0) rectangle (308,-54);
      \fill[card,csann!12] (324,0) rectangle (470,-54);
      \foreach \x in {148,310}
        \draw[-{Stealth[length=4pt]},cspast,line width=.75pt] (\x,-27) -- ++(12,0);
      \node[t] at (6,-12) {\textbf{Init}};
      \node[t] at (168,-12) {\textbf{Feedback}};
      \node[t] at (330,-12) {\textbf{MEMI}};
      \node[detail] at (6,-18) {\csnohyph #1};
      \node[detail] at (168,-18) {\csnohyph #2};
      \node[detail] at (330,-18) {\csnohyph #3};}
    \begin{scope}[shift={(0,234)}]
      \node[t,font=\csfont\fontsize{9.2}{11}\selectfont] at (0,143) {\textbf{(a) StopCube:} stop the cube on its \textbf{fifth} crossing of the target};
      \node[img] at (0,0) {\includegraphics[width=220pt,height=132.84pt]{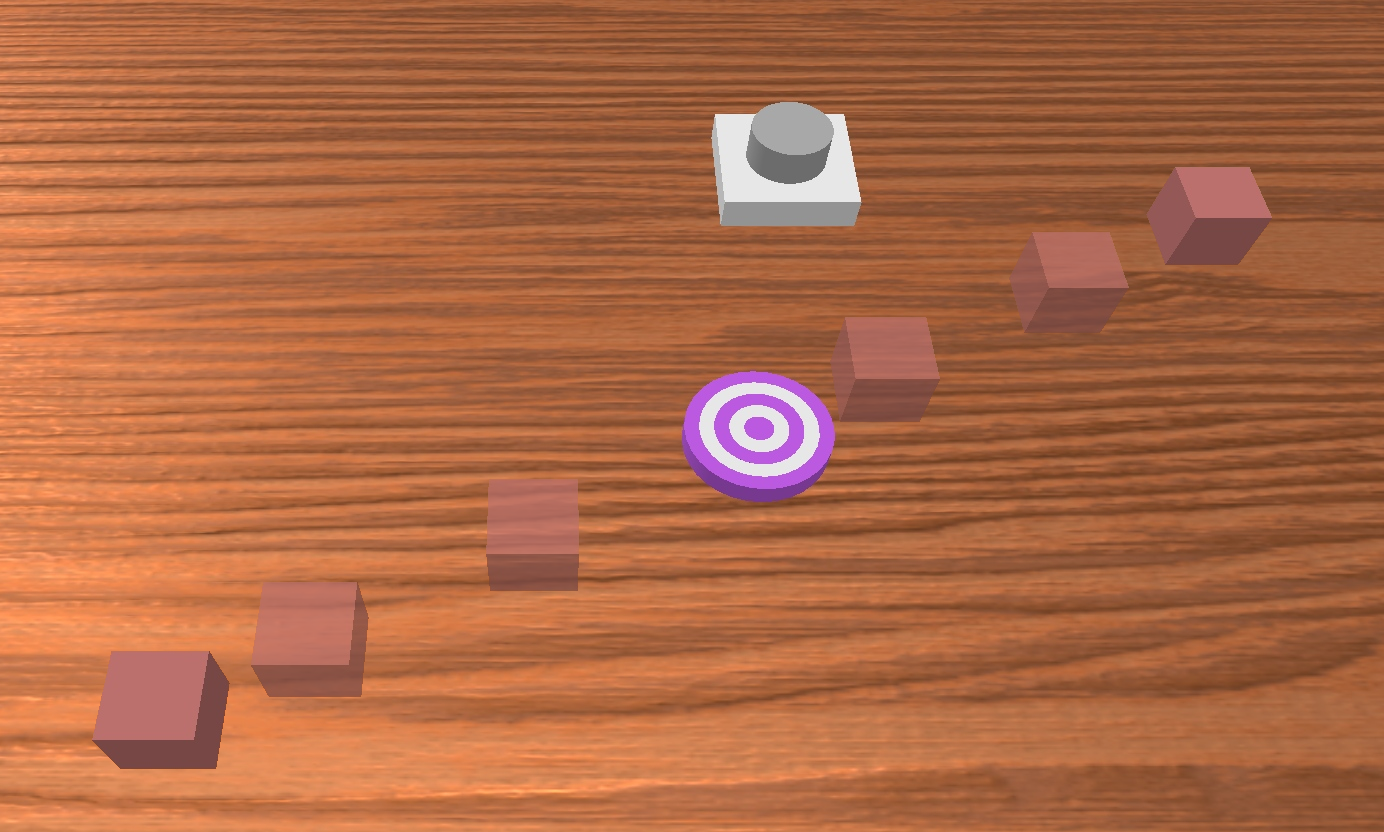}};
      \draw[{Stealth[length=6pt]}-{Stealth[length=6pt]},white,line width=1.8pt] (49,12) -- (202,89.5);
      \node[c] at (110,-12) {The cube moves back and forth across the target};
      \node[rotate=90,text=csbad] at (229,101) {\textbf{Init}};
      \node[rotate=90,text=csgood] at (229,32) {\textbf{MEMI}};
      \foreach \y/\r in {69/init,0/memi}
        \foreach \x/\k in {238/1,316/2,394/3}
          \node[img] at (\x,\y) {\includegraphics[width=76pt]{qual/case_sc_\r_\k.png}};
      \node[tag,fill=black,fill opacity=.6,text opacity=1] at (314,69) {Waits};
      \node[tag,fill=black,fill opacity=.6,text opacity=1] at (314,0) {Presses};
      \draw[csbad,line width=1.4pt] (394,69) rectangle ++(76,63.84);
      \draw[csgood,line width=1.4pt] (394,0) rectangle ++(76,63.84);
      \node[tag,fill=csbad] at (470,69) {Past target \ding{55}};
      \node[tag,fill=csgood] at (470,0) {On target \ding{51}};
      \node[c] at (276,-12) {After four crossings};
      \node[c] at (354,-12) {Fifth crossing};
      \node[c] at (432,-12) {Outcome};
      \begin{scope}[shift={(0,-20)}]
        \cscomparison
          {\csfield{passage\_count}, \csfield{last\_side}\\Track the number of crossings and the cube's last observed side.}
          {The count and side alone do not tell the policy when the cube will reach the target again.}
          {\textcolor{csgood}{\csfield{+ motion\_history}}\\Store timestamped cube positions to predict the next crossing.}
      \end{scope}
    \end{scope}
    \draw[cspast!35] (0,148) -- (470,148);
    \begin{scope}[shift={(0,39)}]
      \node[t,font=\csfont\fontsize{9.2}{11}\selectfont] at (0,92) {\textbf{(b) VideoPlaceButton:} place the cube on the target used \textbf{right after} the button press};
      \foreach \x/\f in {0/before,92/press,184/after}
        \node[img] at (\x,14) {\includegraphics[width=88pt]{qual/case_vpb_\f.png}};
      \node[c] at (44,2) {Before: left target};
      \node[c] at (136,2) {Button press};
      \node[c] at (228,2) {After: middle target};
      \foreach \x/\f/\k/\target/\mark in {290/init/csbad/Left/55,382/memi/csgood/Middle/51}{
        \node[img] at (\x,14) {\includegraphics[width=88pt]{qual/case_vpb_\f.png}};
        \node[tag,fill=\k] at (\x+88,14) {\target{} target \ding{\mark}};
        \draw[\k,line width=1.4pt] (\x,14) rectangle ++(88,66);}
      \node[c,text=csbad] at (334,2) {\textbf{Init}};
      \node[c,text=csgood] at (426,2) {\textbf{MEMI}};
      \begin{scope}[shift={(0,-6)}]
        \cscomparison
          {\csfield{pre\_press\_target}\\Always store the last target used \textbf{before} the press.}
          {The instruction asks for the target used \textbf{after} the press, but the field stores the one used before it.}
          {\csfield{pre\_press\_target}\\Use the instruction to choose the\\target \textbf{before} or \textbf{after} the press.}
      \end{scope}
    \end{scope}
  \end{tikzpicture}
  \caption{\textbf{Memory refinement in StopCube and VideoPlaceButton.} (a)~Init counts the crossings but presses the button too late to stop the cube on the target. MEMI introduces an additional memory field (\texttt{motion\_history}) to retain the cube's past positions and anticipate the next crossing. (b)~Init records the left target used before the press. MEMI redefines the same field to follow the instruction and places the cube on the middle target used immediately after the press.}
  \label{fig:case-studies}
\end{figure*}

We examine how MEMI changes what the policy remembers and how these changes turn failures into successes (\textbf{RQ4}). Figure~\ref{fig:case-studies} compares Init and MEMI on the same test episodes of two RoboMME tasks, using Luna-Plan. The two cases show that MEMI can refine both which fields the memory contains and what each field records.

\paragraph{Adding a missing field.}
In StopCube, the robot must press a button to stop a moving cube on its \(n\)-th crossing of a target. Because pressing takes time, the policy must anticipate the crossing. The initial memory records only the number of crossings and the side of the target on which the cube was last seen. In a training episode, the policy recalls both correctly but waits when the expert presses. The resulting feedback attributes this error to missing motion information. MEMI adds a \texttt{motion\_history} field with timestamped cube positions and instructs the policy to predict the next crossing from them. On the test episode in Fig.~\ref{fig:case-studies}(a), Init counts all four earlier crossings but presses too late. MEMI presses in time and stops the cube on the target. Over five iterations, success on StopCube rises from 34\% to 94\%.

\paragraph{Redefining an existing field.}
In VideoPlaceButton, the robot watches a video in which a cube is placed on multiple targets, with a button press in between. The instruction asks for the target used right before or right after the press. The initial annotator prompt always stores the target used before the press, so Init fails when the instruction asks for the one used after it (Fig.~\ref{fig:case-studies}(b)). MEMI keeps the field but redefines it to store the target that the instruction refers to. Over five iterations, success rises from 28\% to 84\%.

\subsection{Performance in Real-Robot Experiments}
\label{sec:real-robot}

\paragraph{Experimental setup.}
We investigate whether the gains observed in simulation carry over to a physical robot (\textbf{RQ5}). We evaluate MEMI on a 7-DoF Franka Emika Panda using two memory-dependent tabletop tasks, TrackCube and DrawPattern, adapted from VideoUnmaskSwap and PatternLock in RoboMME~\cite{dai2026robomme}, respectively. Both tasks begin with a 20-second video phase during which the robot remains stationary and observes a human manipulating objects on the tabletop. The robot must retain task-relevant information for the subsequent execution phase. Figure~\ref{fig:real-robot-tasks} in Appendix~\ref{app:real-robot} illustrates both phases for each task.
\begin{itemize}
  \item \textbf{TrackCube.} A person hides a red cube under one of four identical cups and performs five pairwise cup swaps. The robot must track the hidden cube and lift the cup containing it.
  \item \textbf{DrawPattern.} A person moves a red cube across a $3\times3$ grid, visiting six nodes in sequence, with repeated visits allowed. The robot must reproduce the observed sequence exactly using its closed gripper.
\end{itemize}
We divide the video phase into ten consecutive 2-second observation windows. At each step, Init and MEMI update their memory using the current observation window and the previous memory, whereas FullHist receives all observations accumulated so far. During the execution phase, the policy directly predicts end-effector waypoints and gripper commands following the Act setting.

We use Opus~5.5 as the policy model and Fable~5.2 for prompt initialization, memory annotation, and prompt optimization. We collect 10 training trajectories per task and follow the same prompt optimization procedure as in simulation. We evaluate each method on 10 live trials per task using unseen cup-swap sequences and routes. Appendix~\ref{app:real-robot} provides further details on the robot platform and training data collection.

\begin{table}[t]
  \centering
  \caption{\textbf{Real-robot results.} We show that MEMI outperforms both FullHist and Init on TrackCube and DrawPattern. Entries denote the number of successful trials out of 10 trials per task.}
  \label{tab:real-robot-results}
  \small
  \begin{tabular}{lccc}
    \toprule
    Method & TrackCube & DrawPattern & Total \\
    \midrule
    FullHist & 2/10 & 0/10 & 2/20 \\
    Init & 4/10 & 7/10 & 11/20 \\
    MEMI & \textbf{7/10} & \textbf{10/10} & \textbf{17/20} \\
    \bottomrule
  \end{tabular}
\end{table}

\newcommand{\slotok}{\,\ding{51}}
\newcommand{\slotno}{\,\ding{55}}
\newcommand{\tcf}[2]{\includegraphics[width=0.325\linewidth]{qual/tc6_#1_#2.jpg}}
\begin{figure*}[t]
  \centering
  \small
  \begin{minipage}[t]{0.49\textwidth}
    \centering
    \textbf{Init}: Swap~1 moves the cube from right to top.\\[2pt]
    \tcf{init_e1}{0}\hfill\tcf{init_e1}{1}\hfill\tcf{init_e1}{2}\\[3pt]
    \begin{tabular}{@{}lll@{}}
      \toprule
      Memory & 0\,s (before) & 2\,s (after) \\
      \midrule
      \texttt{cube\_slot} & \texttt{right}\slotok & \texttt{right}\slotno \\
      \texttt{cube\_cup\_moving} & \texttt{true} & \texttt{true} \\
      \bottomrule
    \end{tabular}
  \end{minipage}\hfill
  \begin{minipage}[t]{0.49\textwidth}
    \centering
    \textbf{MEMI}: Swap~2 moves the cube from left to top.\\[2pt]
    \tcf{memi_e2}{0}\hfill\tcf{memi_e2}{1}\hfill\tcf{memi_e2}{2}\\[3pt]
    \begin{tabular}{@{}lll@{}}
      \toprule
      Memory & 2\,s (before) & 4\,s (after) \\
      \midrule
      \texttt{cube\_slot} & \texttt{left}\slotok & \texttt{top}\slotok \\
      \texttt{cube\_cup\_moving} & \texttt{false} & \texttt{true} \\
      \texttt{swap\_from\_slot} & \texttt{none} & \texttt{left} \\
      \bottomrule
    \end{tabular}
  \end{minipage}
  \caption{\textbf{Memory refinement in TrackCube.} Init loses track of the target cup when a swap spans two observation windows. MEMI introduces an additional memory field (\texttt{swap\_from\_slot}) to retain the cup's source location during a swap. \ding{51} and \ding{55} indicate correct and incorrect location estimates, respectively. The two panels show separate trials.}
  \label{fig:real-robot-memory-tc}
\end{figure*}

\paragraph{Quantitative results.}
Table~\ref{tab:real-robot-results} shows that Init outperforms FullHist on both TrackCube and DrawPattern. The gap is particularly pronounced on DrawPattern, where FullHist visits nodes out of order or moves to incorrect positions despite access to the full observation history. In some trials, execution stops with an error before the robot completes the route. As in simulation, MEMI further improves upon Init on both tasks. These results suggest that the gains observed in simulation carry over to real-world robot manipulation.

\paragraph{Qualitative analysis.}
As in Section~\ref{sec:case-studies}, we examine how MEMI changes what the policy remembers and how it updates its memory (\textbf{RQ4}). For each task, we compare the memory updates of Init and MEMI in separate trials where Init fails and MEMI succeeds (Figs.~\ref{fig:real-robot-memory-tc} and~\ref{fig:real-robot-memory-dp}). Videos and step-by-step memory records for all real-robot trials are available on our project page.

\noindent\emph{TrackCube.} Figure~\ref{fig:real-robot-memory-tc} illustrates how MEMI improves object tracking by introducing an additional memory field. Init records the target cup's location and whether it is moving. However, when a swap spans two observation windows, the policy can lose track of the cup because it does not retain its previous location. MEMI additionally records the source location of an ongoing swap, allowing the policy to distinguish where the cup started from where it is moving.

\newcommand{\dpimg}[1]{\includegraphics[width=0.155\textwidth]{qual/dp9_#1.jpg}}
\providecommand{\bad}[1]{\textcolor{red}{\textbf{#1}}}
\begin{figure*}[t]
  \centering
  \small
  \setlength{\tabcolsep}{1.5pt}
  \begin{tabular}{@{}r@{\hspace{4pt}}cccccc@{}}
    & 0\,s & 2\,s & 4\,s & 6\,s & 8\,s & 10\,s \\
    \raisebox{8pt}{\rotatebox{90}{Init}} & \dpimg{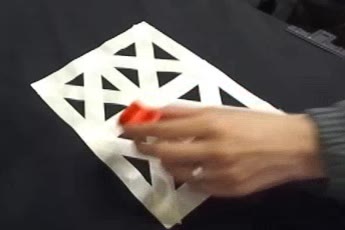} & \dpimg{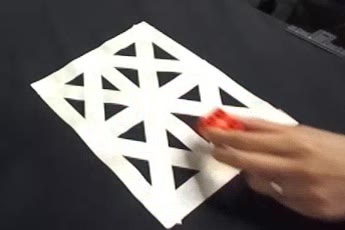} & \dpimg{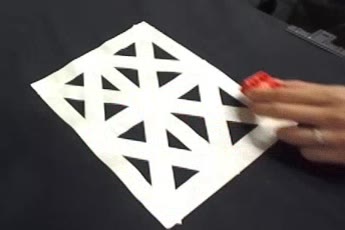} & \dpimg{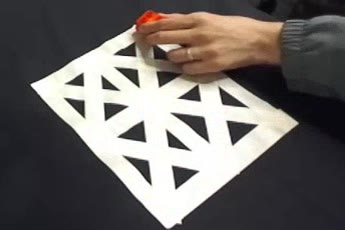} & \dpimg{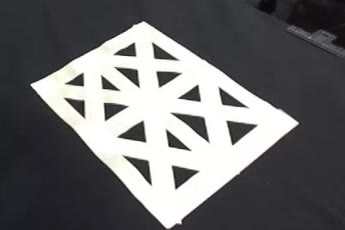} & \dpimg{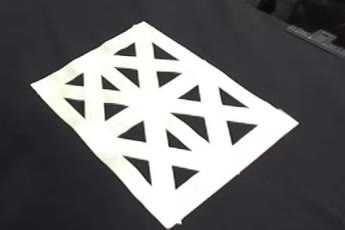} \\
    & \texttt{\bad{5},8} & \texttt{\bad{5},8,5,6} & \texttt{\bad{5},8,5,6,3,2} & \texttt{\bad{5},8,5,6,3,2,1} & \texttt{\bad{5},8,5,6,3,2,1} & \texttt{\bad{5},8,5,6,3,2,1} \\[4pt]
    \raisebox{4pt}{\rotatebox{90}{MEMI}} & \dpimg{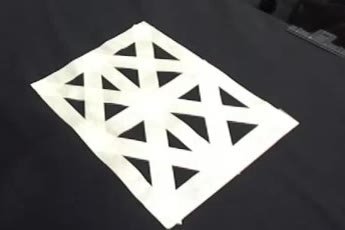} & \dpimg{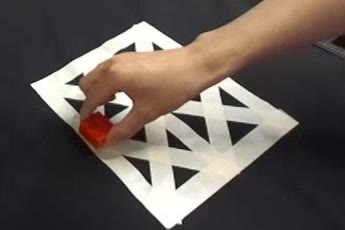} & \dpimg{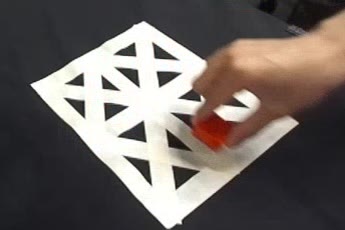} & \dpimg{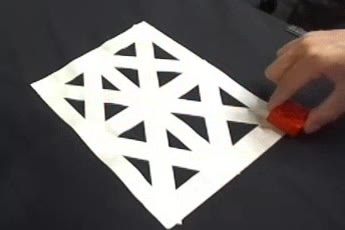} & \dpimg{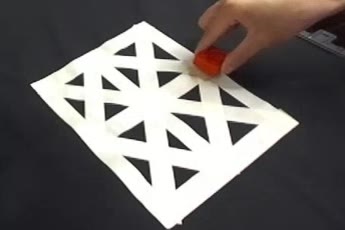} & \dpimg{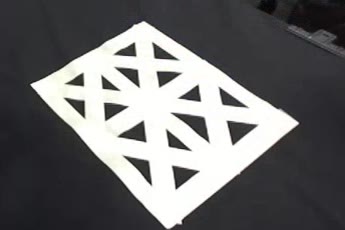} \\
    & \texttt{none} & \texttt{8} & \texttt{8,5} & \texttt{8,5,6,3} & \texttt{8,5,6,3,2} & \texttt{8,5,6,3,2,1} \\
  \end{tabular}
  \caption{\textbf{Memory refinement in DrawPattern.} Init incorrectly records a pass over node~5 as a visit (red). MEMI refines the memory update rule to record a visit only when consecutive frames confirm that the cube has paused near a node. The two rows show separate trials with the same route \mbox{(8, 5, 6, 3, 2, 1)}.}
  \label{fig:real-robot-memory-dp}
\end{figure*}

\Needspace{9\baselineskip}
\noindent\emph{DrawPattern.} Figure~\ref{fig:real-robot-memory-dp} illustrates how MEMI refines the policy prompt to specify when to record a node visit. Init records the last observed node in each observation window and sometimes mistakes a pass over a node for a visit. MEMI removes this field and appends a node to the sequence only when consecutive frames confirm that the cube has paused near it and the node differs from the last recorded one. This prevents incidental passes from introducing spurious nodes into the sequence.

Together, these examples illustrate how MEMI refines what the policy remembers and how it updates its memory.

\FloatBarrier

\section{Conclusion}
\label{sec:conclusion}

We have shown that memory supervision derived from human demonstrations can be suboptimal and may become a bottleneck for downstream policy performance. To address this limitation, we cast robot memory modeling as an inverse problem, inferring what a robot should remember from demonstrated actions. This formulation enables an offline self-improvement framework that jointly refines memory supervision and policy behavior. Our approach achieves state-of-the-art performance across RoboMME, MIKASA-Robo, and real-world tasks.

The current formulation of MEMI has three limitations. First, it relies on expert demonstrations to identify errors in the policy's actions. To learn from its own attempts, a robot would need to identify when a failure stems from what it remembered and when it stems from how it acted. Second, the policy runs a reasoning model at every step, making inference costly even though prompt optimization takes place offline. Distilling the policy's memory updates and action predictions into a smaller model could reduce this cost. Finally, our experiments leave open how well the learned memory updates generalize to longer tasks. In TrackCube, for example, we could train on sequences of five swaps and measure how accurately the robot tracks the target cup as the number of swaps increases.

\section{Acknowledgments}

We thank Marcel Torne, Ajay Sridhar, Anubha Mahajan, Tian Gao, and Sohyeon Kim for their helpful feedback on an early draft of the paper and real-world experiments.
This work was supported by an NSF CAREER Award and Volkswagen, with additional API credits provided by OpenAI and Anthropic.

\bibliography{refs}
\clearpage
\appendix
\section*{Appendix}
\section{Implementation Details}
\label{app:implementation}

\subsection{Prompt Initialization and Optimization}
\label{app:prompt-optimization}

For each task, we use five expert demonstrations to initialize the annotator prompt \(\phi^{(0)}\) and policy prompt \(\theta^{(0)}\). We jointly refine these prompts while keeping all model weights fixed. We implement TextGrad's textual gradient descent procedure~\cite{yuksekgonul2025textgrad} directly through model APIs without using the TextGrad library.

At each iteration, the annotator generates memory supervision for every step in a minibatch of complete demonstrations. Under teacher forcing, the policy receives the task instruction \(q\), the current observation \(o_t\), and the annotator's memory from the preceding step \(\tilde m_{t-1}\). At each step, the policy predicts an action, updates its memory, and reports which fields it used. The backward pass combines diagnoses of prediction errors with reports of field usage across the minibatch to produce a textual critique for each prompt. The optimizer revises both prompts using these critiques and the history of earlier prompts and feedback.

Table~\ref{tab:roles} lists the model calls in Algorithm~\ref{alg:memi}. The policy model performs the forward pass of \(\pi_\theta\). All other calls use the model selected for prompt optimization in each experiment.

\begingroup
\setlength{\intextsep}{6pt}
\begin{table}[!h]
  \centering
  \small
  \caption{\textbf{Model calls in MEMI.} Each call receives fixed instructions for its role. The annotator and policy also follow their current prompts \(\phi\) and \(\theta\) during the forward pass. The backward pass and optimizer treat these prompts as text to critique and revise.}
  \label{tab:roles}
  \setlength{\tabcolsep}{4pt}
  \setlength{\aboverulesep}{2pt}
  \setlength{\belowrulesep}{2pt}
  \begin{tabularx}{\textwidth}{@{}l p{0.39\textwidth}X@{}}
    \toprule
    Model call & Input & Output \\
    \midrule
    \texttt{initializer.initialize} & Five expert demonstrations with actions at each step. & The initial prompts \(\phi^{(0)}\) and \(\theta^{(0)}\). \\
    \midrule
    \texttt{annotator.forward} & Annotator prompt \(\phi\) and minibatch \(\mathcal B\). & Memory annotations \(\tilde M\) for all steps. \\
    \midrule
    \texttt{policy.forward} & Policy prompt \(\theta\), instruction \(q\), observation \(o_t\), and previous annotated memory \(\tilde m_{t-1}\). & Predicted action \(\hat a_t\), updated memory \(m_t\), and fields used \(U_t\). \\
    \midrule
    \texttt{policy.backward} & Policy inputs and outputs, expert action \(a_t\), and annotated memory \(\tilde m_t\). & Diagnosis of the failed step and the missing information or instruction. \\
    \midrule
    \texttt{annotator.backward} & \(\phi\), \(\theta\), the annotated minibatch, step-level diagnoses, and flagged fields. & Textual critiques \(d\phi\) and \(d\theta\). \\
    \midrule
    \texttt{optimizer.step} & Prompt history from initialization through the current iteration, prior feedback, and critiques \(d\phi\) and \(d\theta\). & Revisions to \(\phi\) and \(\theta\). \\
    \bottomrule
  \end{tabularx}
\end{table}
\endgroup

\subsection{Feedback Generation}
\label{app:feedback}

For each action error or memory mismatch (Eqs.~\ref{eq:suf} and~\ref{eq:pred}), the backward pass identifies the fact or instruction that could have prevented it and attributes the error to the memory annotation, the policy prompt, or both. To assess necessity, we compute the fraction of minibatch steps at which each field appears in the policy's reported set \(U_t\). We flag fields with a usage rate of at most \(5\%\), including those never used (Eq.~\ref{eq:nec}).

These diagnoses and flagged fields inform the critiques \(d\phi\) and \(d\theta\) of the annotator and policy prompts, respectively. The optimizer draws on prior revisions to derive general rules from recurring errors.

\noindent The following excerpts illustrate the instructions for each stage.\par
\textbf{Diagnosing individual errors} (\texttt{policy.backward})
\begin{quote}\small
``Say what fact would have let you give the recorded answer.''
\end{quote}
\textbf{Synthesizing feedback across episodes} (\texttt{annotator.backward})
\begin{quote}\small
``You have the whole minibatch, so write what holds across these episodes rather than one clause for each step that reported something.''
\end{quote}
\textbf{Revising both prompts} (\texttt{optimizer.step})
\begin{quote}\small
``Where several reports are the same failure in different words, write the one rule that covers all of them instead of a clause for each.''
\end{quote}

\section{Experimental Details}
\label{app:experimental-details}

\subsection{Simulation Experiments}
\label{app:sim-details}

\paragraph{Benchmarks and evaluation protocol.}
On RoboMME~\cite{dai2026robomme}, we use the provided training demonstrations and evaluate each of the 16 tasks on 50 test episodes. For end-to-end control (Act), we use the evaluation framework of Embodied-Astra~\cite{jedlicki2026embodiedastra} with a limit of 50 policy calls per episode. On MIKASA-Robo~\cite{cherepanov2026mikasa}, we follow the official VLA protocol and evaluate each of the five tasks on 100 episodes using the official environments and test seeds~\cite{shi2026memoryvla,yin2026simplememvla}. Each optimized configuration is based on a single run. All model calls use low reasoning effort.

\paragraph{Policy inputs and outputs.}
At each decision step \(t\), Init and MEMI receive the task instruction \(q\), the previous memory \(m_{t-1}\), and the observations collected since the preceding decision. FullHist retains all observations and policy responses in a single conversation throughout the episode.
\begin{itemize}
  \item \textbf{RoboMME, Plan.} The policy selects a subgoal from a fixed set of task-specific templates and supplies the target object's pixel coordinates \([y,x]\) when required. For example, BinFill includes the template ``press the button at \(\langle y,x\rangle\)''. We use semantic segmentation of the \(256\times256\) front-camera image to describe each visible object by type and location (e.g., ``green cube at [69, 111]''). The description also includes the gripper's position, height, and finger opening, as well as object states such as whether the gripper holds an object.
  \item \textbf{RoboMME, Act.} The policy predicts an end-effector pose \([x,y,z,\text{roll},\text{pitch},\text{yaw}]\) and commands the gripper to open, close, or maintain its current state. A motion planner moves the arm to the predicted pose. The policy may instead hold the arm stationary for 1 to 300 environment steps. Inputs include \(256\times256\) front-camera frames, the current wrist-camera frame, the end-effector pose, finger positions, elapsed environment steps, and camera calibration. The policy receives neither depth measurements nor object coordinates.
  \item \textbf{MIKASA-Robo, Act.} The policy predicts a target end-effector position and a gripper opening in \([0,1]\). It receives \(128\times128\) images from the overhead and wrist cameras and the robot's proprioceptive state, without depth measurements.
\end{itemize}

\paragraph{Decision steps.}
Each time step \(t\) in Section~\ref{sec:inverse} denotes a policy decision. An action may span multiple environment steps.
\begin{itemize}
  \item \textbf{RoboMME, Plan.} In demonstrations, each subgoal onset marks a decision step. During evaluation, the policy acts when RoboMME's ground-truth controller completes the preceding subgoal.
  \item \textbf{RoboMME, Act.} In demonstrations, we mark each change in waypoint or gripper command and sample every 30 environment steps while the arm is stationary. During evaluation, the policy acts once the robot reaches the commanded waypoint and gripper state.
  \item \textbf{MIKASA-Robo, Act.} Each environment step is a decision step in both demonstrations and evaluation.
\end{itemize}
On RoboMME, we sample observations every 16 environment steps between decisions and at each decision.

\paragraph{Error criteria.}
Table~\ref{tab:error-criteria} defines the action errors \(\mathcal D_a\) and memory mismatches \(\mathcal D_m\) used to assess sufficiency and predictability, respectively (Eqs.~\ref{eq:suf} and~\ref{eq:pred}). Either error triggers the feedback procedure in Appendix~\ref{app:feedback}.

\begin{table}[t]
  \centering
  \small
  \caption{\textbf{Error criteria for Plan and Act.} Any listed condition suffices to flag an error.}
  \label{tab:error-criteria}
  \setlength{\tabcolsep}{4pt}
  \begin{tabular}{p{0.1\linewidth}p{0.4\linewidth}p{0.4\linewidth}}
    \toprule
    & Action error (\(\mathcal D_a\)) & Memory mismatch (\(\mathcal D_m\)) \\
    \midrule
    Plan & (i) The subgoal is not in the task’s list.\newline (ii) The subgoal differs from the expert’s.\newline (iii) The object closest to the predicted pixel coordinates is not the expert’s target. & A predicted field differs from its annotation. For pixel coordinates \([y,x]\), we allow a deviation of up to 10 pixels. \\
    \midrule
    Act & (i) The predicted waypoint position differs from the expert's by more than \(\tau\), where \(\tau=1\)\,cm on RoboMME and \(\tau=3\)\,cm on MIKASA-Robo.\newline (ii) The predicted gripper state differs from the demonstrated state.\newline (iii) The predicted wait duration differs from the demonstrated duration by more than four environment steps. & A predicted field falls outside the tolerance for its type. Counts, Boolean values, and text must match exactly. Keyframes must match in order, with a tolerance of one sampling interval per frame (16 environment steps on RoboMME and one on MIKASA-Robo). We allow a deviation of up to \(\tau\) for coordinates and use the declared field tolerance for other numerical values. \\
    \bottomrule
  \end{tabular}
\end{table}

\paragraph{Episode termination.}
Episodes end when the environment signals success or failure, the policy returns an invalid output, or a limit is reached. On RoboMME, we limit Plan to 50 subgoals and Act to 1,300 environment steps or 50 policy calls, whichever comes first. On MIKASA-Robo, we use the official task limits of 25--60 environment steps.

\subsection{Real-Robot Experiments}
\label{app:real-robot}
\label{app:real-robot-setup}

\begin{figure*}[t]
  \centering
  \includegraphics[width=1.0\textwidth]{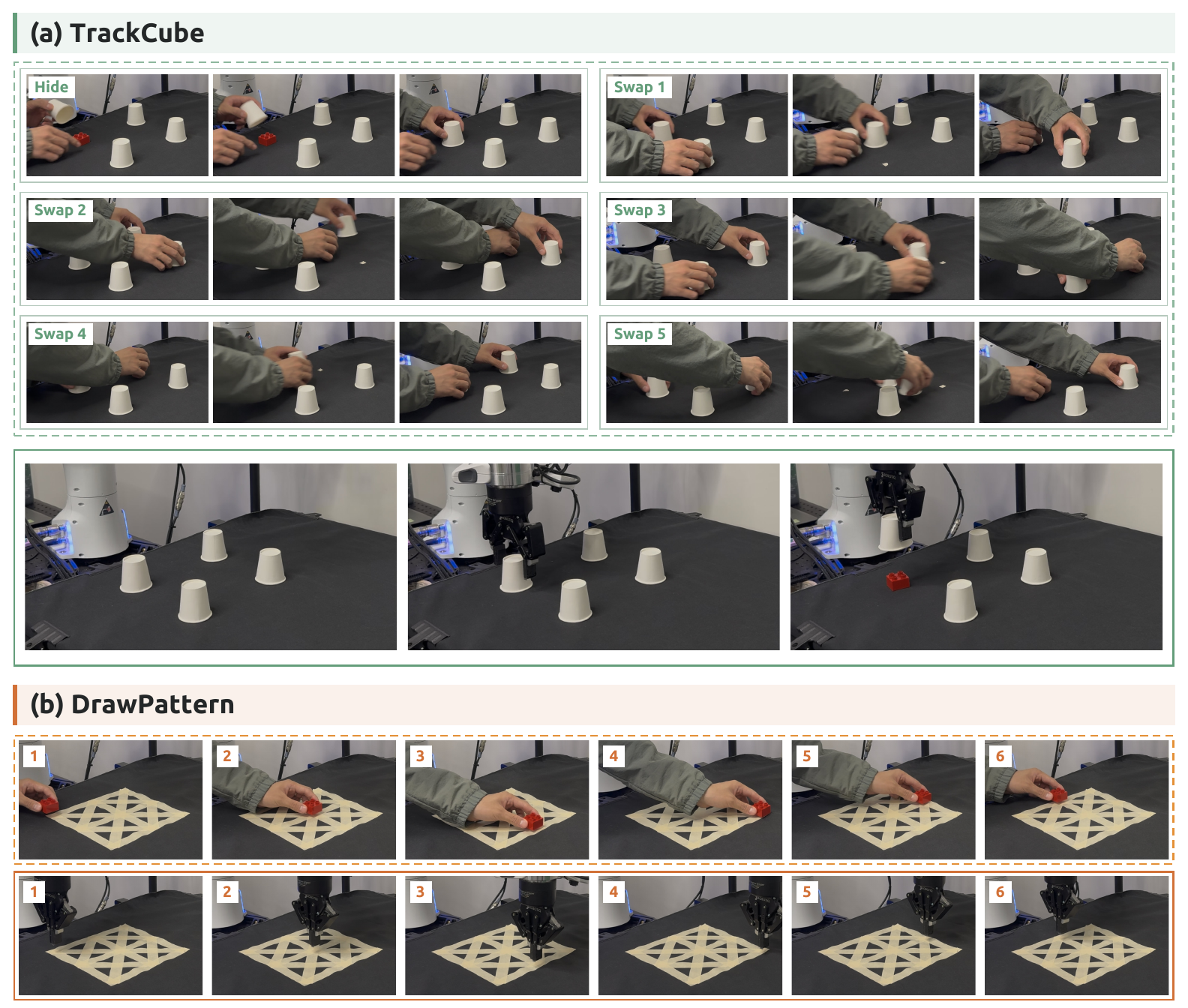}
  \caption{\textbf{Real-robot tasks.} For each task, the upper dashed box shows the human actions during the video phase, and the lower solid box shows the robot's actions during the execution phase. In TrackCube, a person hides a red cube under one of four identical white cups (Hide) and performs five pairwise cup swaps (Swap 1--5). The robot must track the hidden cube through these swaps and lift the cup containing it. In DrawPattern, a person moves a red cube through a sequence of six nodes on a $3\times3$ grid, with repeated visits allowed. The robot must reproduce the same node sequence with its closed gripper, preserving the visit order. Numbers 1--6 indicate corresponding steps in the observed and reproduced sequences.}
  \label{fig:real-robot-tasks}
\end{figure*}

\begin{figure}[t]
  \centering
  \includegraphics[width=.47\linewidth]{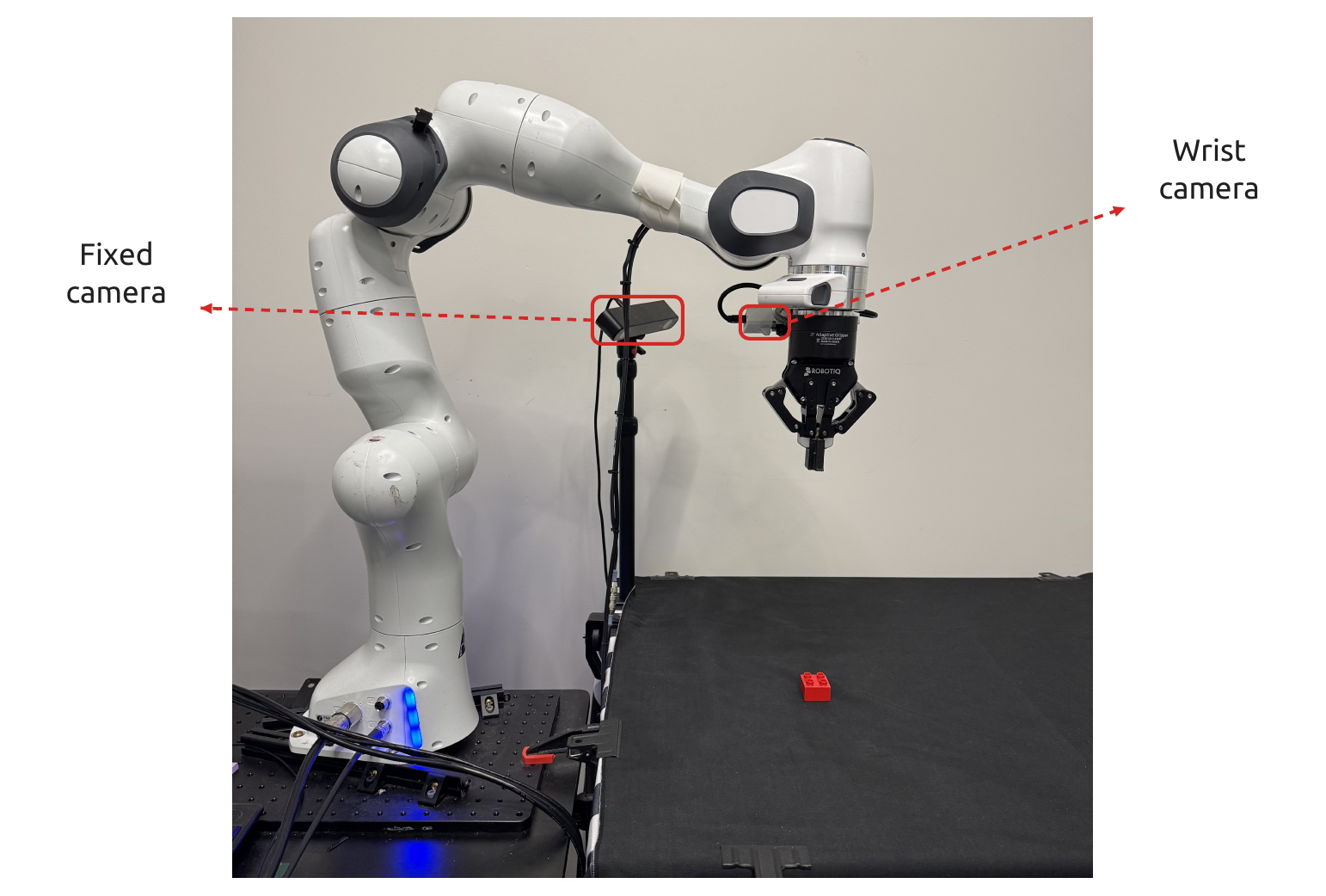}
  \caption{Real-robot platform setup.}
  \label{fig:real-robot-platform}
\end{figure}

\paragraph{Tasks and platform.}
In TrackCube, the robot must track which of four identical cups conceals the cube as the cups exchange positions. In DrawPattern, it must distinguish visits from passes over intermediate nodes and remember the order of visits, including repetitions (Fig.~\ref{fig:real-robot-tasks}). We use a 7-DoF Franka Emika Panda with two ZED cameras, one fixed and one mounted on the wrist (Fig.~\ref{fig:real-robot-platform}).

\paragraph{Policy inputs and outputs.}
As in the Act setting of Section~\ref{sec:e2e}, the policy predicts end-effector waypoints and gripper commands. Both tasks use RGB images from the fixed camera at 5~Hz. TrackCube additionally uses images from the wrist camera. We supply the coordinates of all cup locations or grid nodes so that the policy can select targets from memory without estimating their coordinates from images.

\paragraph{Training trajectories and optimization.}
We collect 10 training trajectories per task. For each trajectory, we record a separate 20-second video of a person swapping the cups or moving the cube along the grid. A script then controls the robot to execute the corresponding solution.

To evaluate how the policy retains information as the sequence unfolds, we divide the video phase into ten consecutive 2-second observation windows. At each step, Init and MEMI update their memory using only the current window and the preceding memory. FullHist receives all observations up to that step. At all ten steps, the expert action is to keep the robot stationary. During the execution phase, the script provides expert waypoints for lifting the correct cup or reproducing the observed sequence.

For each task, we initialize both prompts from five training trajectories. MEMI refines the prompts over five iterations, independently sampling five trajectories per iteration. We use Opus~5.5 as the policy model and Fable~5.2 for prompt initialization, memory annotation, and prompt optimization.

\paragraph{Evaluation protocol.}
We evaluate each method on 10 live trials per task using previously unseen cup-swap sequences and grid routes. At each execution step, the policy receives new observations and predicts the next waypoint and gripper command. Success requires lifting the cup containing the cube in TrackCube or reproducing the exact six-node sequence with the closed gripper in DrawPattern.

\section{Additional Results}
\label{app:detailed-results}
\label{app:simulation-results}

\subsection{Per-Task Results}
\label{app:per-task}

\begin{figure*}[tp]
\centering
\includegraphics[width=\linewidth]{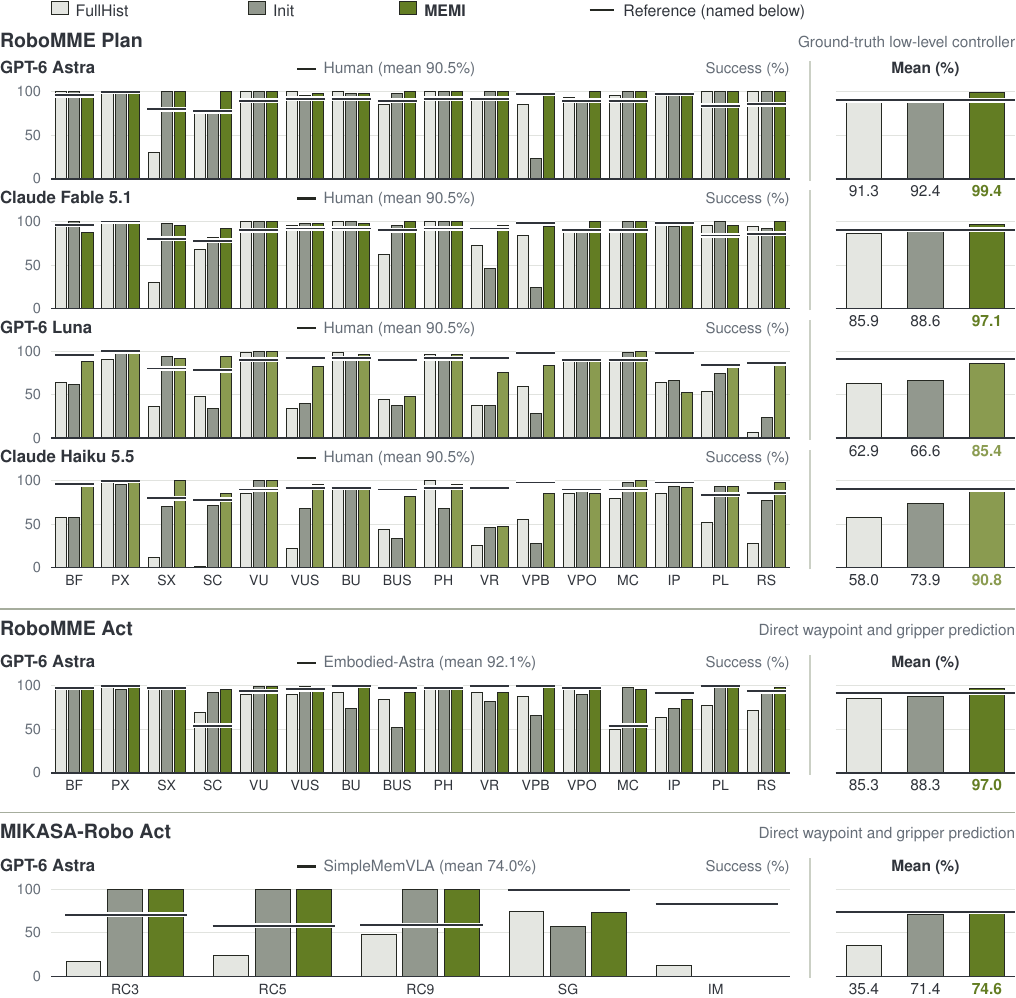}
\caption{\textbf{Per-task comparison across policies and interfaces.} Task success rates for FullHist, Init, and MEMI on RoboMME with Plan and Act, and on MIKASA-Robo with Act. Black marks show the published references taken from the cited studies: the human question-answering reference for RoboMME Plan~\cite{dai2026robomme}, Embodied-Astra for RoboMME Act~\cite{jedlicki2026embodiedastra}, and SimpleMemVLA for MIKASA-Robo Act~\cite{yin2026simplememvla}. RoboMME uses 50 test episodes per task and MIKASA-Robo uses 100. Means are the average of the success rates. RoboMME tasks: BF: BinFill; PX: PickXtimes; SX: SwingXtimes; SC: StopCube; VU: VideoUnmask; VUS: VideoUnmaskSwap; BU: ButtonUnmask; BUS: ButtonUnmaskSwap; PH: PickHighlight; VR: VideoRepick; VPB: VideoPlaceButton; VPO: VideoPlaceOrder; MC: MoveCube; IP: InsertPeg; PL: PatternLock; RS: RouteStick. MIKASA-Robo tasks: RC3, RC5, RC9: RememberColor3, 5, 9; SG: ShellGameTouch; IM: InterceptMedium.}
\label{fig:detailed-results}
\end{figure*}

Figure~\ref{fig:detailed-results} reports per-task success rates for the simulation experiments in Section~\ref{sec:planner}. On RoboMME, MEMI's largest gains over Init occur on StopCube and RouteStick for Luna-Plan, VideoPlaceButton for Haiku-Plan, and ButtonUnmaskSwap for Astra-Act. In contrast, success rates change little on PickXtimes, VideoUnmask, and MoveCube, where Init already achieves near-perfect performance.

On MIKASA-Robo, ShellGameTouch is the only task on which MEMI outperforms Init. Both methods succeed on every episode of the three RememberColor tasks and fail on every episode of InterceptMedium.

For Fig.~\ref{fig:sim-results}(b), we use published baseline results from the RoboMME leaderboard and the original studies~\cite{dai2026robomme,choi2026ponderpounce,yin2026simplememvla,jedlicki2026embodiedastra,robomme2026leaderboard}. For Fig.~\ref{fig:sim-results}(c), we use the baseline results reported by SimpleMemVLA~\cite{yin2026simplememvla}.

\clearpage
\begin{table*}[t]
\centering
\fontsize{9}{15.5}\selectfont
\setlength{\tabcolsep}{0pt}
\caption{\textbf{Task-level ablation results.} Success rates (\%) over 50 test episodes per task. All: Init-all-data. Pol.: policy-only. $-$S, $-$P, $-$N: w/o sufficiency, predictability, necessity. See Sections~\ref{sec:ablation} and~\ref{sec:principle-effects} for the conditions.}
\label{tab:task-ablations}
\begin{tabular*}{\linewidth}{@{\extracolsep{\fill}}lrrrrrrr@{\hspace{3pt}}|rrrrrrr@{\hspace{3pt}}|rrr@{}}
\toprule
 & \multicolumn{7}{c|}{Luna-Plan} & \multicolumn{7}{c|}{Haiku-Plan} & \multicolumn{3}{c}{Astra-Act} \\
Task & Init & All & Pol. & $-$S & $-$P & $-$N & MEMI & Init & All & Pol. & $-$S & $-$P & $-$N & MEMI & Init & Pol. & MEMI \\
\midrule
BinFill & 62 & 80 & 68 & 92 & 80 & 90 & 88 & 58 & 98 & 88 & 86 & 86 & 94 & 96 & 98 & 80 & 98 \\
PickXtimes & 100 & 98 & 96 & 96 & 94 & 94 & 98 & 96 & 100 & 100 & 98 & 100 & 100 & 100 & 96 & 100 & 100 \\
SwingXtimes & 94 & 90 & 94 & 98 & 92 & 100 & 92 & 70 & 88 & 100 & 100 & 100 & 98 & 100 & 96 & 100 & 100 \\
StopCube & 34 & 54 & 34 & 36 & 94 & 88 & 94 & 72 & 66 & 72 & 72 & 82 & 82 & 86 & 92 & 90 & 96 \\
VideoUnmask & 100 & 96 & 100 & 100 & 100 & 100 & 100 & 100 & 100 & 100 & 100 & 100 & 100 & 100 & 100 & 100 & 100 \\
VideoUnmaskSwap & 40 & 64 & 78 & 80 & 94 & 82 & 82 & 68 & 82 & 80 & 88 & 96 & 86 & 96 & 100 & 98 & 96 \\
ButtonUnmask & 90 & 96 & 98 & 98 & 98 & 98 & 96 & 90 & 98 & 96 & 98 & 96 & 96 & 92 & 74 & 90 & 100 \\
ButtonUnmaskSwap & 38 & 42 & 40 & 42 & 46 & 50 & 48 & 34 & 48 & 64 & 82 & 50 & 68 & 82 & 52 & 96 & 92 \\
PickHighlight & 90 & 94 & 96 & 92 & 94 & 98 & 96 & 68 & 88 & 94 & 100 & 88 & 100 & 96 & 100 & 98 & 100 \\
VideoRepick & 38 & 70 & 64 & 78 & 74 & 82 & 76 & 46 & 60 & 68 & 84 & 76 & 86 & 48 & 82 & 92 & 92 \\
VideoPlaceButton & 28 & 76 & 26 & 74 & 86 & 82 & 84 & 28 & 86 & 50 & 26 & 66 & 86 & 86 & 66 & 66 & 100 \\
VideoPlaceOrder & 90 & 82 & 86 & 84 & 84 & 88 & 90 & 88 & 86 & 88 & 88 & 90 & 94 & 86 & 90 & 90 & 100 \\
MoveCube & 98 & 100 & 98 & 100 & 100 & 98 & 100 & 98 & 100 & 100 & 100 & 100 & 100 & 100 & 98 & 98 & 96 \\
InsertPeg & 66 & 76 & 52 & 58 & 66 & 76 & 52 & 94 & 92 & 94 & 84 & 88 & 92 & 92 & 74 & 40 & 84 \\
PatternLock & 74 & 82 & 98 & 84 & 86 & 90 & 86 & 94 & 96 & 100 & 98 & 96 & 98 & 94 & 100 & 100 & 100 \\
RouteStick & 24 & 46 & 80 & 64 & 18 & 86 & 84 & 78 & 72 & 96 & 100 & 96 & 100 & 98 & 94 & 100 & 98 \\
\midrule
Mean & 66.6 & 77.9 & 75.5 & 79.8 & 81.6 & 87.6 & 85.4 & 73.9 & 85.0 & 86.9 & 87.8 & 88.1 & 92.5 & 90.8 & 88.3 & 89.9 & 97.0 \\
\bottomrule
\end{tabular*}
\end{table*}

\subsection{Ablation Results}
\label{app:ablations}

\paragraph{Refining memory supervision.}
Table~\ref{tab:task-ablations} reports the RoboMME results in Figs.~\ref{fig:ablation} and~\ref{fig:principle-ablation} by task. On VideoPlaceButton, MEMI outperforms Policy-only in all three settings. On VideoRepick, the two methods perform equally well for Astra-Act, but MEMI achieves a higher success rate for Luna-Plan and a lower one for Haiku-Plan. MEMI also outperforms Init-all-data on RouteStick for both planners, even though both methods have access to the same demonstrations.

\paragraph{Feedback from individual principles.}
For Luna-Plan, withholding sufficiency feedback reduces success most on StopCube, whereas withholding predictability feedback reduces success most on RouteStick. For Haiku-Plan, the corresponding tasks are VideoPlaceButton and ButtonUnmaskSwap. Withholding necessity feedback has little effect on mean success for Haiku-Plan, yet success increases on VideoRepick and decreases on ButtonUnmaskSwap.

\clearpage
\begin{table*}[t]
\centering
\fontsize{9}{9.95}\selectfont
\setlength{\aboverulesep}{1.5pt}
\setlength{\belowrulesep}{2pt}
\caption{\textbf{Paired comparisons on the test episodes.} Each row compares two conditions, A and B, on the same test episodes, with 50 episodes per task on RoboMME and 100 on MIKASA-Robo. Rates are the success rates (\%) of A and B. ``Only A / only B'' counts the episodes that only A succeeds on and the episodes that only B succeeds on. Episodes on which both or neither succeed do not enter the test. The $p$-value is from an exact two-sided McNemar test on these two counts.}
\label{tab:paired-comparisons}
\begin{tabular}{lrrr}
\toprule
Comparison (A versus B) & Rates (A / B) & Only A / only B & $p$ \\
\midrule
\multicolumn{4}{l}{\textbf{Luna-Plan} (800 paired episodes)} \\
Init versus FullHist & 66.6 / 62.9 & 112 / 82 & $0.037$ \\
MEMI versus Init & 85.4 / 66.6 & 190 / 40 & $1.44\times 10^{-24}$ \\
MEMI versus Policy-only & 85.4 / 75.5 & 128 / 49 & $2.49\times 10^{-9}$ \\
MEMI versus w/o S & 85.4 / 79.8 & 95 / 50 & $2.32\times 10^{-4}$ \\
MEMI versus w/o P & 85.4 / 81.6 & 88 / 58 & $0.016$ \\
MEMI versus w/o N & 85.4 / 87.6 & 56 / 74 & $0.136$ \\
Policy-only versus Init & 75.5 / 66.6 & 121 / 50 & $5.64\times 10^{-8}$ \\
Init-all-data versus Init & 77.9 / 66.6 & 148 / 58 & $2.94\times 10^{-10}$ \\
MEMI versus Init-all-data & 85.4 / 77.9 & 117 / 57 & $6.32\times 10^{-6}$ \\
\midrule
\multicolumn{4}{l}{\textbf{Haiku-Plan} (800 paired episodes)} \\
Init versus FullHist & 73.9 / 58.0 & 190 / 63 & $5.53\times 10^{-16}$ \\
MEMI versus Init & 90.8 / 73.9 & 152 / 17 & $2.75\times 10^{-28}$ \\
MEMI versus Policy-only & 90.8 / 86.9 & 61 / 30 & $0.002$ \\
MEMI versus w/o S & 90.8 / 87.8 & 66 / 42 & $0.026$ \\
MEMI versus w/o P & 90.8 / 88.1 & 58 / 37 & $0.040$ \\
MEMI versus w/o N & 90.8 / 92.5 & 29 / 43 & $0.125$ \\
Policy-only versus Init & 86.9 / 73.9 & 128 / 24 & $2.35\times 10^{-18}$ \\
Init-all-data versus Init & 85.0 / 73.9 & 132 / 43 & $1.02\times 10^{-11}$ \\
MEMI versus Init-all-data & 90.8 / 85.0 & 74 / 28 & $5.91\times 10^{-6}$ \\
\midrule
\multicolumn{4}{l}{\textbf{Fable-Plan} (800 paired episodes)} \\
Init versus FullHist & 88.6 / 85.9 & 77 / 55 & $0.067$ \\
MEMI versus Init & 97.1 / 88.6 & 85 / 17 & $4.7\times 10^{-12}$ \\
\midrule
\multicolumn{4}{l}{\textbf{Astra-Plan} (800 paired episodes)} \\
Init versus FullHist & 92.4 / 91.3 & 53 / 44 & $0.417$ \\
MEMI versus Init & 99.4 / 92.4 & 57 / 1 & $4.09\times 10^{-16}$ \\
\midrule
\multicolumn{4}{l}{\textbf{Astra-Act (RoboMME)} (800 paired episodes)} \\
Init versus FullHist & 88.3 / 85.3 & 94 / 70 & $0.072$ \\
MEMI versus Init & 97.0 / 88.3 & 84 / 14 & $2.46\times 10^{-13}$ \\
MEMI versus FullHist & 97.0 / 85.3 & 111 / 17 & $4.25\times 10^{-18}$ \\
MEMI versus Policy-only & 97.0 / 89.9 & 71 / 14 & $2.43\times 10^{-10}$ \\
Policy-only versus Init & 89.9 / 88.3 & 56 / 43 & $0.228$ \\
\midrule
\multicolumn{4}{l}{\textbf{Astra-Act (MIKASA-Robo)} (500 paired episodes)} \\
Init versus FullHist & 71.4 / 35.4 & 220 / 40 & $2.71\times 10^{-31}$ \\
MEMI versus Init & 74.6 / 71.4 & 17 / 1 & $1.45\times 10^{-4}$ \\
MEMI versus FullHist & 74.6 / 35.4 & 223 / 27 & $1.49\times 10^{-39}$ \\
\bottomrule
\end{tabular}
\end{table*}

\subsection{Statistical Comparisons}
\label{app:statistics}

We pair outcomes by test episode and pool pairs across tasks within each setting (Table~\ref{tab:paired-comparisons}). We report unadjusted \(p\)-values from exact two-sided McNemar tests. With one optimization run per configuration, these tests capture variation across episodes but cannot assess variability across runs.

MEMI outperforms Init in all six settings (Fig.~\ref{fig:sim-results}, \(p<0.001\)), Policy-only in all three settings, and Init-all-data for both planners (Fig.~\ref{fig:ablation}, \(p<0.01\) for both sets of comparisons). For both planners, withholding sufficiency or predictability feedback lowers success rates (\(p<0.05\)). The increases observed without necessity feedback are not statistically significant (Fig.~\ref{fig:principle-ablation}, \(p>0.1\)).

\end{document}